\pdfoutput=1
\documentclass[10pt,twocolumn,letterpaper]{article}
\usepackage[pagenumbers]{cvpr}
\usepackage{xspace}
\usepackage{cuted}
\usepackage{colortbl}
\usepackage{makecell}
\usepackage{fontawesome5}
\definecolor{best}{RGB}{255,180,180}
\definecolor{second}{RGB}{255,210,180}
\definecolor{third}{RGB}{255,240,180}
\newcommand{\ours}{DriveForge\xspace}
\newcommand{\blfootnote}[1]{%
  \begingroup
  \renewcommand\thefootnote{}\footnote{#1}%
  \addtocounter{footnote}{-1}%
  \endgroup
}

\definecolor{cvprblue}{rgb}{0.21,0.49,0.74}
\usepackage[pagebackref,breaklinks,colorlinks,allcolors=cvprblue]{hyperref}
\def\confName{CVPR}
\def\confYear{2027}
\newcommand{\PaperTitle}{DriveForge: An Open Foundation for Multi-Camera Driving Video Synthesis and Real-Time Simulation}

\title{\PaperTitle}

\author{
  Tianle Chen\textsuperscript{1},
  Yizao Tang\textsuperscript{1},
  Junhao Wang\textsuperscript{1},
  Suzhe Xu\textsuperscript{2},
  Yiyang Tian\textsuperscript{1},
  Qiyu Dai\textsuperscript{1},\\
  Mengyu Chu\textsuperscript{1},
  Pengshuai Wang\textsuperscript{1},
  Baoquan Chen\textsuperscript{1},
  Wenzheng Chen\textsuperscript{1$\dagger$}\\
  \textsuperscript{1}Peking University \qquad
  \textsuperscript{2}Huaqiao University\\[0.45em]
  {\normalsize\sffamily
    \href{https://linghaictl.github.io/DriveForge}{\faGlobe\hspace{0.35em}Project Page}
    \qquad
    \href{https://github.com/linghaiCTL/DriveForge}{\faGithub\hspace{0.35em}Code}
    \qquad
    \href{https://huggingface.co/Magnefic/DriveForge}{\faCube\hspace{0.35em}Models}
  }
}

\begin{document}
\maketitle
\blfootnote{\textsuperscript{$\dagger$}Corresponding author.}
\begin{strip}
  \vspace{-5.6em}
  \centering
  \includegraphics[width=\linewidth]{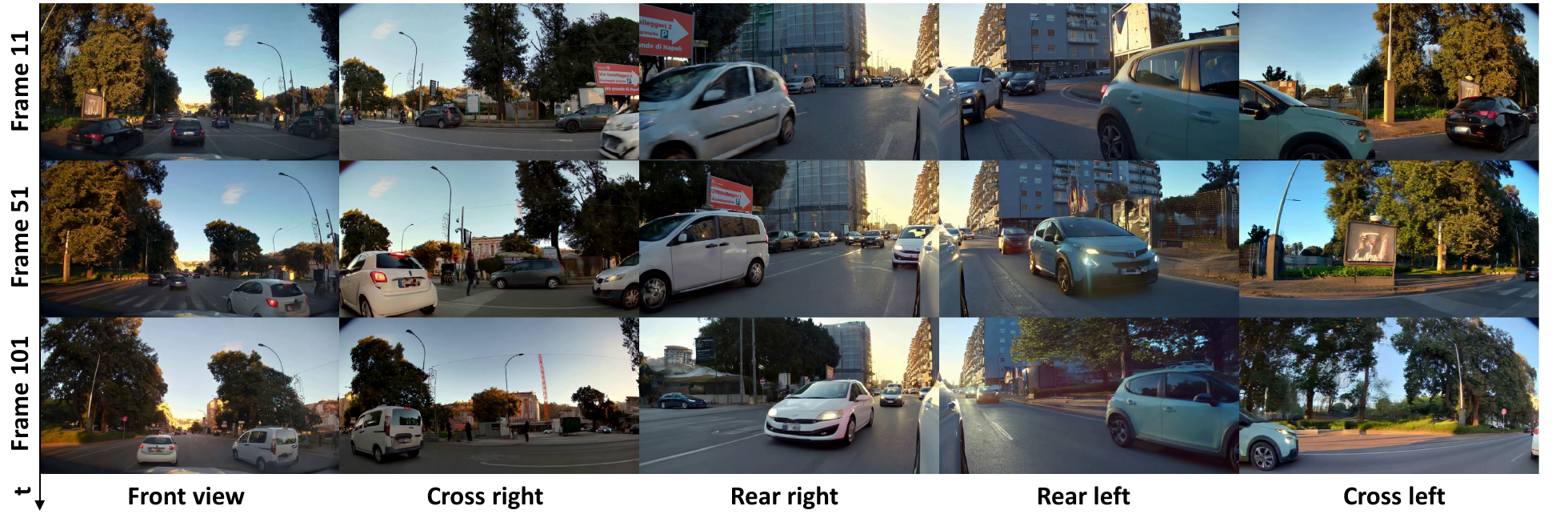}
  \captionof{figure}{\textbf{Multi-camera driving video generation with \ours.} Our unified training framework supports high-fidelity, controllable data synthesis and real-time autoregressive generation. The examples show jointly generated five-camera video sequences, illustrating visual fidelity, cross-view consistency, and temporal coherence.}
  \label{fig:teaser}
\end{strip}

\begin{abstract}
Scalable training and evaluation of autonomous driving policies call for generative engines that support both controllable data synthesis and high-fidelity, real-time multi-camera simulation. Yet few open models jointly provide these capabilities. To address this gap, we introduce \ours, a multi-camera driving video model family supporting high-fidelity autoregressive video generation. Starting from a pre-trained video diffusion model, \ours incorporates multi-camera modeling and driving-specific conditioning to construct a bidirectional world model, then transfers these capabilities to a causal model through distillation. We further demonstrate the utility of \ours through several applications, including rare scenario synthesis, scenario editing and real-time interactive video generation, highlighting its potential as a foundation for further research in autonomous driving. On the validation sets of three driving datasets, \ours achieves state-of-the-art FID and FVD among the evaluated baselines. 
\end{abstract}

\section{Introduction}
\label{sec:introduction}
Training and evaluating autonomous driving policies require diverse data and realistic interactive environments~\cite{caesar2020nuscenes,CARLA}, motivating generative engines that combine controllable data synthesis with high-fidelity, real-time multi-camera closed-loop simulation. Recent advances in video generation have improved visual fidelity and temporal coherence, making video models a promising foundation for such environments~\cite{wan22repo,CogVideoX,HunyuanVideo}.
Conditioned on past observations and actions, these models can generate future visual observations, offering a path toward controllable data synthesis and interactive simulation~\cite{Genie,DBLP:conf/nips/AlonsoJMKSPF24,UniSim}.

Generative world models have also emerged in autonomous driving, where they synthesize temporally evolving camera observations conditioned on structured driving signals such as ego trajectories, HD maps, 3D object layouts, and semantic scene representations~\cite{wang2023drive,MagicDriveV2,GAIA,cosmos2_5,OmniDreams,nvidia2026cosmos3}.
Proprietary driving world models have demonstrated high-fidelity and controllable generation, but remain unavailable to the community~\cite{GAIA}.
Open models have explored complementary capabilities: Cosmos-Transfer2.5-Multiview~\cite{cosmos2_5} focuses on high-fidelity, controllable multi-camera synthesis, while OmniDreams~\cite{OmniDreams} and Cosmos 3~\cite{nvidia2026cosmos3} target real-time autoregressive generation for closed-loop simulation.
Despite this progress, few open models jointly provide high-fidelity and robust multi-camera generation, structured controllability, and real-time autoregressive rollout, limiting reproducible research on generative simulation and driving policy development.

To bridge this gap, we introduce \ours, a family of multi-camera driving video models supporting high-fidelity and causal driving video generation.
Our framework first equips the pretrained video diffusion model with structured driving conditioning and joint multi-camera modeling, enabling controllable generation of synchronized views while preserving the strong visual priors acquired during pretraining.
This stage yields a bidirectional driving world model that serves as a high-fidelity generator for controllable multi-camera scenario synthesis.
We further develop a three-stage distillation pipeline comprising causalization, Causal Consistency Distillation (Causal CD)~\cite{CausalForcingPP}, and distribution matching distillation (DMD)~\cite{yin2024dmd}, which progressively converts the bidirectional model into an autoregressive few-step generator while preserving visual fidelity, temporal coherence, and cross-view consistency.
The resulting causal model jointly generates five synchronized camera streams in real time, supporting its use as a visual generation backend for interactive driving simulation.

We evaluate \ours on PAV, nuScenes, and Waymo, covering diverse driving distributions and heterogeneous camera rigs.
On PAV, our bidirectional model reduces FID and FVD by 26.3\% and 49.3\%, respectively, compared with the strongest baselines for each metric in five-camera generation under our evaluation protocol.
Through our causalization and distillation pipeline, the distilled causal model achieves real-time autoregressive generation while reducing FID and FVD by 8.8\% and 39.7\%, respectively, relative to the same baselines.
Beyond quantitative evaluation, we demonstrate \ours in controllable synthesis of rare and safety-critical scenarios, video generation from novel viewpoints, and real-time video synthesis.
Together, these results establish \ours as a reusable generative foundation for high-fidelity multi-camera video generation and real-time autoregressive synthesis.

The key capabilities of \ours are summarized as follows:
\begin{itemize}
    
    \item \textbf{Unified training framework.}
     \ours provides a multi-stage training framework that transforms an open pretrained video generation model into high-fidelity bidirectional and autoregressive multi-camera driving world models.

    \item \textbf{High-fidelity and controllable driving video generation.}
    \ours jointly generates synchronized camera streams with high visual fidelity and temporal coherence across heterogeneous camera rigs, and incorporates multiple conditions through a unified conditioning interface, providing broad flexibility for downstream applications.
    
    \item \textbf{Broad evaluation and applications.}
    We evaluate \ours on PAV, nuScenes, and Waymo, demonstrating \ours has competitive generation quality across driving benchmarks. We further illustrate applications to rare scenario synthesis, novel-view video generation, and real-time multi-camera generation.
    
    \item \textbf{Open and extensible foundation for driving video generation.}
    \ours will be publicly available, establishing it as a reusable foundation for subsequent research such as driving data generation, interactive simulation, and driving policy development.
\end{itemize}

\section{Related Work}
\label{sec:related}

\subsection{Generative Driving World Models}
Generative driving world models aim to simulate dynamic driving environments through video generation.
DriveDreamer and Drive-WM explore future driving scene generation from real-world data~\cite{wang2023drive,Drive-WM}.
MagicDrive, WoVoGen, and Panacea advance controllable multi-camera synthesis through geometric conditioning and cross-view modeling~\cite{MagicDrive,WoVoGen,Panacea}.
Vista and GAIA-2 improve fidelity and controllability~\cite{Vista,GAIA}, while Cosmos-Drive-Dreams scales synthetic driving data generation~\cite{CosmosDriveDreams}.
DriveArena, RAYNOVA, FAR-Drive, M$^{4}$World, OmniDreams, and Cosmos 3-based simulation models further explore autoregressive generation and interactive simulation~\cite{DriveArena,RAYNOVA,FARDrive,M4World,OmniDreams,nvidia2026cosmos3}.
Building on these efforts, \ours unifies high-fidelity, controllable multi-camera synthesis and real-time autoregressive generation within a single training framework, transferring the capabilities of a bidirectional driving world model to a few-step causal generator.

\begin{figure*}[t]
  \centering
  \includegraphics[width=\textwidth]{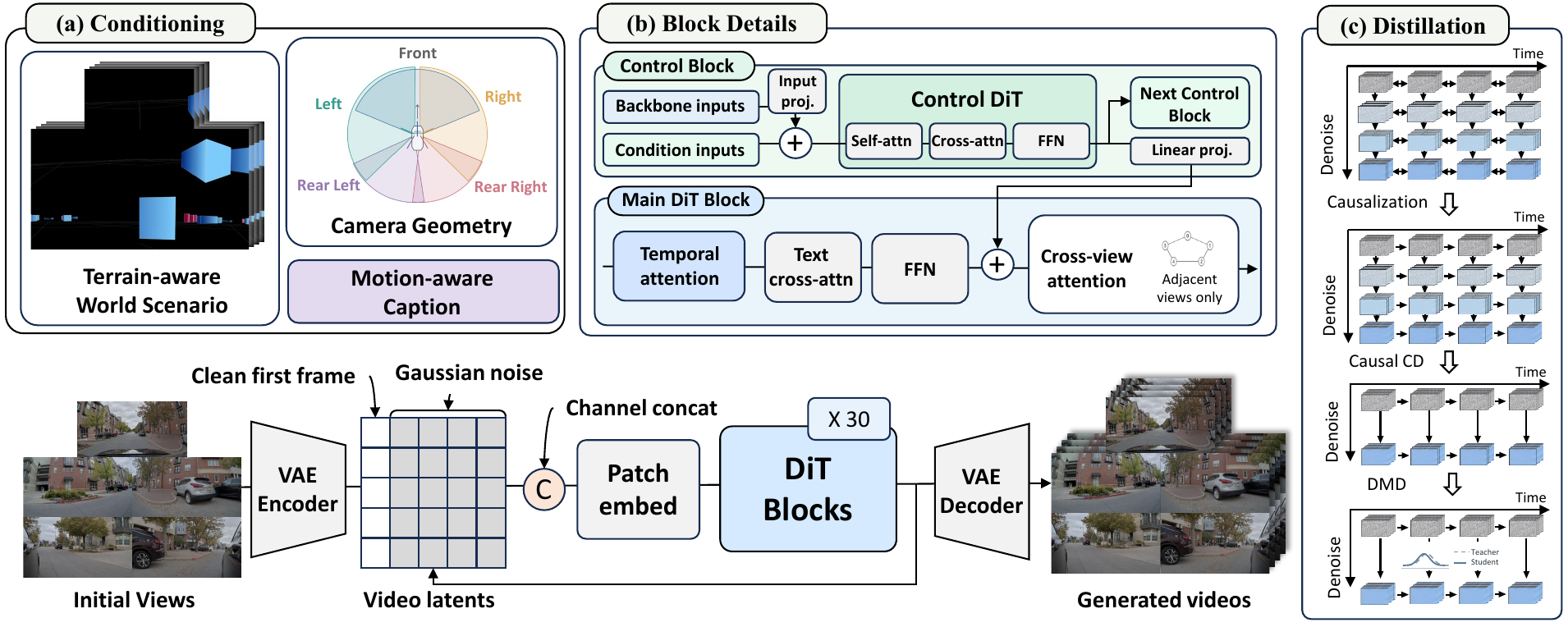}
  \caption{\textbf{Overview of \ours.} Given initial views, our model generates multi-camera driving videos conditioned on terrain-aware world scenarios, camera geometry, and motion-aware captions. The video DiT integrates ControlNet for structured conditioning and cross-view attention for inter-camera consistency. The bidirectional model is then causalized, distilled into a few-step generator via causal consistency distillation, and refined with DMD for high-quality, real-time autoregressive generation.}
  \label{fig:framework}
\end{figure*}

\subsection{Diffusion Distillation}

Diffusion models achieve high generation quality but rely on costly iterative denoising, motivating distillation into few-step generators.
VideoLCM, Phased Consistency Models, and T2V-Turbo employ consistency distillation~\cite{VideoLCM,PCM,T2V-Turbo}, while DMD and DMD2 optimize generators through distribution matching~\cite{yin2024dmd,dmd2}.
For streaming generation, CausVid distills a bidirectional teacher into a few-step causal generator~\cite{CausVid}, and Self Forcing mitigates exposure bias through training on self-generated context~\cite{huang2025selfforcing}.
Causal Forcing and Causal Forcing++ improve autoregressive student initialization through causal ODE distillation and causal consistency distillation, respectively~\cite{CausalForcing,CausalForcingPP}.
Building on these advances, \ours combines causalization, causal consistency distillation, and DMD to transfer visual fidelity, cross-view consistency, and controllability to a real-time multi-camera autoregressive generator.

\section{Method}
\label{sec:method}

We present \ours, a training framework for building controllable multi-camera driving world models from a pretrained video diffusion model.
Given initial observations, temporally aligned world-scenario conditions, camera geometry, and textual descriptions, \ours jointly generates synchronized video streams for multiple cameras.

As illustrated in Fig.~\ref{fig:framework}, the training process proceeds in two phases.
The first phase constructs a high-fidelity bidirectional model by introducing a multi-view latent representation, explicit camera conditioning, cross-view interaction, and driving-specific control.
The second phase transforms the model into a causal autoregressive generator: causalization adapts the bidirectional model to chunk-causal generation, causal consistency distillation initializes a four-step student, and Self-Forcing DMD refines the student through on-policy autoregressive rollouts.
This staged design combines high-fidelity multi-camera generation with efficient causal rollout, providing a common foundation for controllable data synthesis and interactive driving simulation.

\subsection{Data Preparation}
\label{sec:data}

We prepare training data from PhysicalAI Autonomous Vehicles (PAV), Waymo, and nuScenes~\cite{nvidia2025pav,sun2020waymo,caesar2020nuscenes}, using synchronized multi-camera videos, camera calibrations, ego poses, and structured scene annotations.
We further process these data through terrain-aware world-scenario rendering and trajectory-guided captioning, to provide explicit conditioning on ground geometry and ego motion for more controllable video generation.

\paragraph{Terrain-aware world-scenario rendering.}
Building on the standard world-scenario representation~\cite{cosmos2_5}, which renders surrounding traffic participants into each camera view, we augment the scene with a world-anchored grid over the ground surface.
This grid encodes local terrain geometry and the ego vehicle's motion relative to the ground, which provides richer geometric and motion cues, enabling \ours to better capture ground structure and ego dynamics during video generation.

\paragraph{Motion-aware captioning.}
Fine-grained ego motion remains difficult for vision-language models to infer reliably from video alone.
Therefore, we introduce a trajectory-guided captioning pipeline that explicitly incorporates recorded ego dynamics.
For each 5-second segment, we first analyze the recorded ego trajectory and convert it into a rule-based textual description.
This trajectory-derived description is incorporated into the captioning instruction, which is provided together with the video to Qwen3.6-27B~\cite{qwen3.6-27b} to generate a caption covering both the driving scene and the ego behavior.

\subsection{Multi-Camera Video Generation}
\label{sec:multiview}
Multi-camera video generation requires temporal coherence within each view and consistency across views.
We retain the pretrained video backbone for within-view spatiotemporal modeling and introduce synchronized cross-view attention between neighboring cameras.
Camera identity embeddings and calibrated ray encodings further provide camera-specific and geometric context for this cross-view interaction.

\paragraph{Multi-camera adaptation.}
To preserve the pretrained backbone's within-view spatiotemporal modeling and adapt the model for multi-camera generation, we process each camera stream separately with shared weights.
Each camera video is encoded and tokenized into $T_\ell$ latent frames with $N$ spatial tokens per frame.
The view dimension is folded into the batch for the shared pretrained DiT, retaining within-view temporal self-attention and the same local 3D rotary positional grid for each view.
All views share the text context, and their generated latents are decoded independently.

To improve cross-view consistency, we append a residual cross-view attention branch after each DiT block, following Cosmos-Transfer2.5~\cite{cosmos2_5}.
Let $\widetilde h^\ell_{v,t}\in\mathbb R^{N\times D}$ denote the block output for view $v$ at latent time $t$, where $D$ is the hidden dimension.
We arrange the available cameras in their physical surround-view order using persistent camera IDs and define $\mathcal N(v)$ as the adjacent views in this ring.
Queries are projected from the pre-normalized current-view features, while keys and values are projected from the concatenated pre-normalized features of neighboring views at the same latent time:
\begin{equation}
h^{\ell+1}_{v,t}
=
\widetilde h^\ell_{v,t}
+
W_O^\ell\operatorname{MHA}\!\left(
Q^\ell_{v,t},
K^\ell_{\mathcal N(v),t},
V^\ell_{\mathcal N(v),t}
\right).
\label{eq:mv_attention}
\end{equation}
Here, $\operatorname{MHA}$ concatenates scaled dot-product attention heads before the output projection $W_O^\ell$ (bias omitted).
Temporal interactions remain within the video backbone, while the cross-view branch exchanges information only between synchronized frames.
Stacked blocks propagate information beyond immediate neighbors.
With at most two neighbors per view, cross-view attention computation scales as $O(|\mathcal V|T_\ell N^2D)$, compared with $O(|\mathcal V|^2T_\ell N^2D)$ for synchronized all-to-all view exchange, excluding within-view attention and projection costs.

\paragraph{Camera identity and ray geometry.}
We use a learned camera-ID embedding $e_v$ to distinguish camera roles and introduce \emph{GeoRay} to describe the calibrated viewing ray at each spatial location.
For each latent-grid location $p$, we identify its corresponding pixel in the preprocessed image and invert the resize and crop transforms to obtain its coordinate $\bar p$ in the calibrated image.
Given the lens-aware inverse projection $\pi_v^{-1}$ and camera-to-ego transform $(R_v,t_v)$, we compute the unit ray direction and its Pl\"ucker moment in the shared ego frame:
\begin{equation}
 d_v(p)=\frac{R_v\pi_v^{-1}(\bar p)}{\|R_v\pi_v^{-1}(\bar p)\|_2},
 \qquad m_v(p)=t_v\times d_v(p).
 \label{eq:mv_rays}
\end{equation}
A pointwise network encodes the seven-channel input $[d_v(p),m_v(p),a_v(p)]$, where $a_v$ is ray validity. 
These features are added to an embedding of a global camera descriptor containing pose, intrinsics, and lens information, then projected to form the geometry map $g_v$, with invalid locations masked out.
We broadcast $e_v$ across space and time and $g_v$ across time, and concatenate them with the video latents as $[z_\sigma^v,e_v,g_v]$ before patch embedding.

\paragraph{Training objective.}
We train on synchronized multi-camera clips with one shared noise level $\sigma$ per clip and independently sampled Gaussian noise entries across views.
Stacking the views as $z_0$, the noisy state and target velocity are
\begin{equation}
 z_\sigma=(1-\sigma)z_0+\sigma\epsilon,
 \qquad u=\epsilon-z_0,\quad \epsilon\sim\mathcal N(0,I).
 \label{eq:mv_flow}
\end{equation}
Let $M$ be one at generated latent entries and zero at observed reference entries.
For image-to-video generation, the first latent frame of \emph{each} camera is observed.
We replace the corresponding noisy entries with their clean encodings, $\widetilde z_\sigma=M\odot z_\sigma+(1-M)\odot z_0$, and assign their tokens zero diffusion timestep.
Let $c$ collect the text, camera features, and observed references.
All views are predicted in one forward pass and optimized with
\begin{equation}
 \mathcal L_{\mathrm{MV}}=
 \mathbb E_{z_0,\epsilon,\sigma}\!\left[
 w(\sigma)\,
 \frac{\|M\odot(v_\theta(\widetilde z_\sigma,\sigma;c)-u)\|_2^2}
      {\|M\|_1}
 \right],
 \label{eq:mv_objective}
\end{equation}
where the mask spans all latent entries and $w$ is the inherited flow-scheduler weighting.

\subsection{Condition Injection}
\label{sec:conditioning}
To provide the fine-grained control needed for diverse downstream applications, we inject view-aligned world-scenario conditions into the video backbone through a ControlNet-based branch~\cite{zhang2023controlnet}.
Each condition video $S_v$ is rendered by projecting shared traffic-participant boxes and a ground grid into camera $v$ at each time step (Sec.~\ref{sec:data}).
We encode $S_v$ with the same frozen video VAE $\mathcal E$ used for RGB frames, followed by a learned control patch embedding $P_c$:
\begin{equation}
 z^s_v=\mathcal E(S_v), \qquad a_v^0=P_c(z^s_v).
 \label{eq:ws_encoding}
\end{equation}
The control embedding uses the same $1\times2\times2$ patch size and spatiotemporal rotary positional grid as the video backbone, preserving spatial and temporal alignment between condition and video tokens.

\paragraph{Condition encoding and injection.}
We process each view with a stack of $J$ control blocks shared across cameras.
The control branch combines the scenario tokens with the backbone input tokens $h_v^0$ to produce residuals conditioned on the current video state.
Given text context $q$ and token-wise timesteps $\boldsymbol{\tau}$, the control features and residuals are computed as follows:
\begin{equation}
 \begin{aligned}
 a_v^{j+1} &= \mathcal C_j\!\left(
 a_v^j+\mathbf{1}_{j=0}W_{\rm in}h_v^0,\,q,\,\tau\right),\\
 r_v^j &= W_{\rm out}^{j}a_v^{j+1},
 \end{aligned}
 \label{eq:ws_control}
\end{equation}
where $j=0,\ldots,J-1$, and the backbone input is introduced only at the first control block.

We pair control block $j$ with backbone block $\ell_j=7j$ and add its residual to the within-view block output $b_v^{\ell_j}$: 
\begin{equation}
 \widetilde h_v^\ell =
 \begin{cases}
 b_v^\ell+\lambda r_v^j, & \ell=\ell_j,\\
 b_v^\ell, & \text{otherwise}.
 \end{cases}
 \label{eq:ws_injection}
\end{equation}
The scalar $\lambda$ controls the residual strength and defaults to one. The resulting features then enter synchronized cross-view attention (Eq.~\eqref{eq:mv_attention}), allowing information from the conditioned views to propagate across cameras.

\begin{table*}[t]
\centering
\caption{\textbf{Multi-view driving video generation on three validation benchmarks.} FID/FVD$_{16}$ measure frame/clip realism using 16 future frames sampled at 10 Hz (0.1--1.6 s), excluding the conditioning frame. ReID measures object identity consistency across frames; FVMD measures motion-distribution fidelity. 3D mAP and mATE assess controllability through frozen image-based detectors, and are omitted for PAV due to the lack of a suitable detector. Scores colored in red and orange indicate the best and second-best performance respectively. Full evaluation details are provided in Appendix~\ref{app:evaluation_protocols}.}
\label{tab:three_dataset_comparison}
\begingroup
\footnotesize
\setlength{\tabcolsep}{2.5pt}
\renewcommand{\arraystretch}{1.00}
\setlength{\aboverulesep}{0.35ex}
\setlength{\belowrulesep}{0.45ex}
\begin{tabular*}{\textwidth}{@{\extracolsep{\fill}}lcccccccc@{}}
\toprule
& \multicolumn{2}{c}{Generation}
& \multicolumn{2}{c}{Visual quality}
& \multicolumn{2}{c}{Temporal Consistency}
& \multicolumn{2}{c}{Controllability} \\
\cmidrule(lr){2-3}\cmidrule(lr){4-5}
\cmidrule(lr){6-7}\cmidrule(lr){8-9}
Method & Resolution & Steps
& FID$\downarrow$ & FVD$_{16}\downarrow$
 & FVMD$\downarrow$ & ReID$\uparrow$
& 3D mAP$\uparrow$ & mATE(m)$\downarrow$ \\
\midrule
\multicolumn{9}{l}{\textbf{(a) PAV: 599 windows from 341 validation scenes}} \\
Cosmos3-Transfer & $1280\times720$ & 35 & 3.279 & 35.652 & 1071.71 & \cellcolor{best}0.8542& - & - \\
Cosmos3-Sim & $1280\times720$ & 4 & 4.208 & 35.384 & 1392.09 & \cellcolor{second}0.8453 & - & - \\
\textbf{Ours (Bi.)} & $1280\times704$ & 50 & \cellcolor{best}2.417 & \cellcolor{best}17.923 & \cellcolor{best}826.43 & 0.8410 & - & - \\
\textbf{Ours (AR)} & $832\times480$ & 4 & \cellcolor{second}2.991 & \cellcolor{second}21.324 & \cellcolor{second}1013.81 & 0.8414 & - & - \\
\midrule
\multicolumn{9}{l}{\textbf{(b) nuScenes: 150 validation scenes}} \\
CTSD-3.5 & $448\times256$ & 40 & 35.962 & 89.624 & 3458.29 & 0.8052 & 8.02 & 0.936 \\
UniMLVG & $448\times256$ & 50 & 28.782 & 96.702 & \cellcolor{second}2800.46 & 0.8104 & 11.34 & \cellcolor{best}0.841 \\
MagicDrive-V2 & $800\times424$ & 30 & 34.427 & 146.800 & 3556.75 & 0.7942 & 10.89 & 0.930 \\
OmniNWM & $800\times448$ & 50 & \cellcolor{second}17.476 & \cellcolor{second}87.459 & 2875.73 & \cellcolor{second}0.8180 & \cellcolor{second}11.35 & 0.919 \\
\textbf{Ours (Bi.)} & $1280\times704$ & 50 & \cellcolor{best}8.363 & \cellcolor{best}42.908 & \cellcolor{best}2263.92 & \cellcolor{best}0.8279 & \cellcolor{best}18.13 & \cellcolor{second}0.853 \\
\midrule
\multicolumn{9}{l}{\textbf{(c) Waymo: 199 validation scenes}} \\
CTSD-3.5 & $448\times256$ & 40 & 35.357 & 126.021 & 3008.87 & 0.8586 & 13.24 & 1.131 \\
UniMLVG & $448\times256$ & 50 & \cellcolor{second}20.867 & \cellcolor{second}75.163 & \cellcolor{best}2375.12 & \cellcolor{second}0.8670 & 17.42 & 1.069 \\
DFoT & $448\times256$ & 32 & 40.115 & 274.550 & 3654.73 & 0.8498 & \cellcolor{second}18.91 & \cellcolor{second}1.021 \\
\textbf{Ours (Bi.)} & $1280\times704$ & 50 & \cellcolor{best}7.270 & \cellcolor{best}40.285 & \cellcolor{second}2381.27 & \cellcolor{best}0.8672 & \cellcolor{best}30.41 & \cellcolor{best}0.773 \\
\bottomrule
\end{tabular*}
\endgroup
\end{table*}
\subsection{Distillation}
\label{sec:distillation}
To enable real-time multi-camera generation, we transfer the bidirectional model's capabilities to a few-step causal generator through causalization, causal consistency distillation, and on-policy distribution matching.
The final stage combines Self Forcing~\cite{huang2025selfforcing} with DMD~\cite{yin2024dmd}, refining the generator through autoregressive rollouts conditioned on its own outputs.
Throughout this section, $c$ denotes the text, temporally aligned world-scenario inputs, camera conditions, and observed first-frame latents.

\paragraph{Causalization.}
To support autoregressive generation, we first apply chunk-wise causal attention to both the video and control branches, while retaining synchronized cross-view attention.
The model is fine-tuned on ground-truth clips with mixed noise levels across chunks, shared across views, including samples with clean history prefixes.
We use an unweighted flow-matching loss over nonreference positions with positive noise.

\paragraph{Causal consistency distillation.}
We then initialize the few-step student through causal consistency distillation~\cite{CausalForcingPP}, using the adapted model as a frozen causal teacher $v_C$.
Sampled chunk-wise noise levels are snapped to a prescribed denoising schedule, and the resulting vector $\boldsymbol{\sigma}$ determines the noisy sequence $z_{\boldsymbol{\sigma}}$ through flow interpolation.
Let $\boldsymbol{\sigma}^{-}$ contain the next lower noise levels, with zero entries unchanged.
Defining the clean predictor as
$F_\theta(z,\boldsymbol{\sigma})=z-\boldsymbol{\sigma}\odot v_\theta(z,\boldsymbol{\sigma})$,
we perform one Euler teacher step and optimize consistency:
\begin{align}
\widehat z_{\boldsymbol{\sigma}^{-}}
&=
z_{\boldsymbol{\sigma}}
+
(\boldsymbol{\sigma}^{-}-\boldsymbol{\sigma})
\odot v_C(z_{\boldsymbol{\sigma}},\boldsymbol{\sigma}),\\
\mathcal L_{\mathrm{CD}}
&=
\mathbb E\!\left[
\left\|
F_\theta(z_{\boldsymbol{\sigma}},\boldsymbol{\sigma})
-
\operatorname{sg}\!\left(
F_{\bar\theta}(\widehat z_{\boldsymbol{\sigma}^{-}},
\boldsymbol{\sigma}^{-})
\right)
\right\|_{M_{\boldsymbol{\sigma}}}^{2}
\right].
\label{eq:causal_cd}
\end{align}
Here, $\bar\theta$ denotes EMA student parameters, $\operatorname{sg}$ stops gradients, and the masked norm averages squared errors over nonreference positions with positive noise.
Shared conditioning arguments are omitted for brevity.

\paragraph{On-policy distribution matching.}
For subsequent DMD training, the student generates chunks using its own clean history.
Let $h_b$ denote the detached KV cache of preceding chunks and $c_b$ the aligned conditions.
Starting from Gaussian noise on unobserved positions, sampling follows
\begin{align}
\widehat{x}_{0,k}^{b}
&=
x_k^b-\sigma_k v_\theta(x_k^b,\sigma_k;c_b,h_b),\\
x_{k+1}^{b}
&=
(1-\sigma_{k+1})\widehat{x}_{0,k}^{b}
+\sigma_{k+1}\epsilon_{k+1}^{b},
\label{eq:sf_sampler}
\end{align}
where $\sigma_1=1>\cdots>\sigma_K>0$,
$\epsilon_{k+1}^{b}\sim\mathcal N(0,I)$, and re-noising applies only before the exit step.
Thus, intermediate clean predictions are re-noised rather than advanced by a deterministic four-step ODE solver.
During DMD training, a uniformly sampled exit step shared across chunks supplies each chunk's clean output, with gradients retained only at that step~\cite{huang2025selfforcing}.
An additional zero-noise forward pass updates the detached KV cache while preserving global temporal positions.
Observed first-frame latents remain fixed throughout sampling and are excluded from all losses.

Let $z$ denote the resulting multi-view latent sequence and $M$ select its nonreference entries.
We sample a shared scoring noise level $\sigma$ and set $\boldsymbol{\sigma}=\sigma M$, preserving the clean reference frames:
\begin{equation}
z_{\boldsymbol{\sigma}}
=
(1-\boldsymbol{\sigma})\odot\operatorname{sg}(z)
+
\boldsymbol{\sigma}\odot\epsilon,
\qquad
\epsilon\sim\mathcal N(0,I).
\end{equation}
A frozen bidirectional teacher $v_T$ and a bidirectional fake model $v_\phi$ evaluate the complete perturbed sequence under the same conditions $c$.
The teacher defines the target distribution, while the fake model tracks the current generator distribution.
Writing $\langle\cdot\rangle_M$ for the mean over nonreference entries, we compute the normalized DMD direction:
\begin{align}
\widehat z_T
&=
z_{\boldsymbol{\sigma}}
-
\boldsymbol{\sigma}\odot
v_T(z_{\boldsymbol{\sigma}},\boldsymbol{\sigma};c),\\
a
&=
\max\!\left(
\left\langle
|\operatorname{sg}(z)-\widehat z_T|
\right\rangle_M,
10^{-6}
\right),\\
d
&=
\frac{\boldsymbol{\sigma}}{a}\odot
\left[
v_T(z_{\boldsymbol{\sigma}},\boldsymbol{\sigma};c)
-
v_\phi(z_{\boldsymbol{\sigma}},\boldsymbol{\sigma};c)
\right].
\end{align}
The generator is optimized through a detached-target surrogate:
\begin{equation}
\mathcal L_G
=
\tfrac12
\left\langle
\bigl(z-\operatorname{sg}(z-d)\bigr)^2
\right\rangle_M.
\label{eq:sf_generator}
\end{equation}
Gradients pass only through the generated sequence, without differentiating through either scoring model or the normalization.
The fake model is fitted to the same detached rollout through flow matching:
\begin{equation}
\mathcal L_F
=
\left\langle
\left[
v_\phi(z_{\boldsymbol{\sigma}},\boldsymbol{\sigma};c)
-
\bigl(\epsilon-\operatorname{sg}(z)\bigr)
\right]^2
\right\rangle_M.
\label{eq:sf_fake}
\end{equation}
During this stage, we update only the control branches of the generator and fake model, keeping their remaining parameters and the teacher frozen.

\section{Experiments}

\begin{figure}[t]
    \centering
    \includegraphics[width=\linewidth]{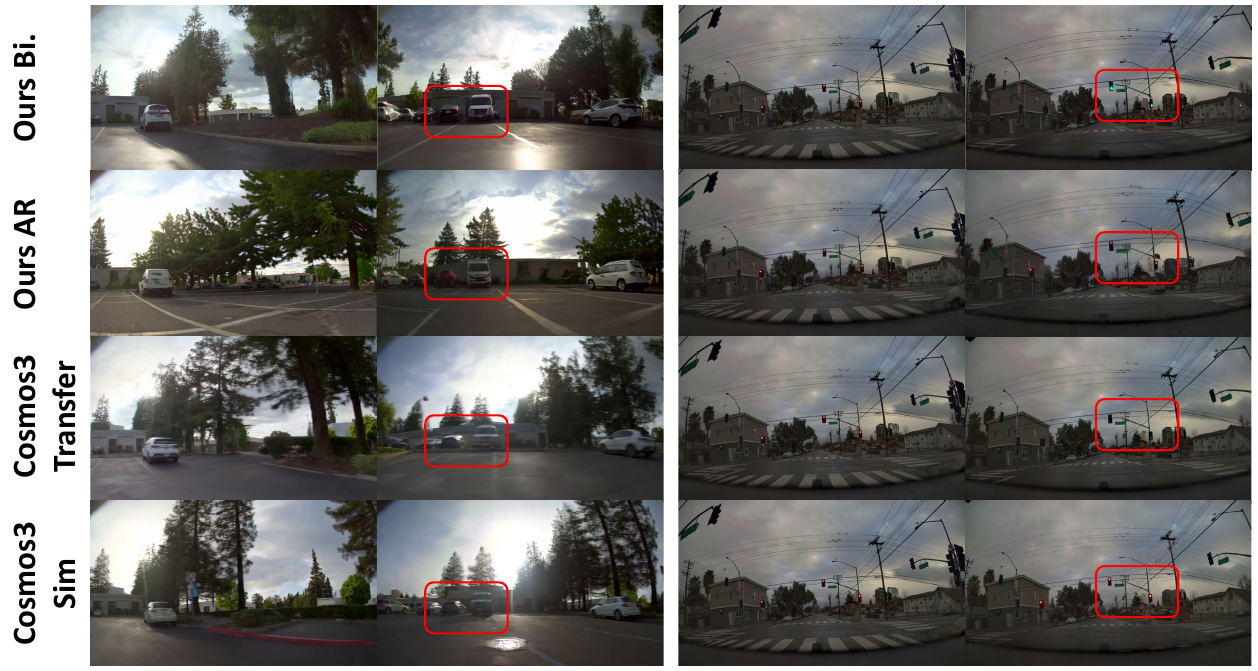}
    \caption{Qualitative comparison of \ours and Cosmos 3.}
    \label{fig:qualitative_comparison}
\end{figure}

\subsection{Experimental Setup}
\paragraph{Bidirectional model training.}
Built on Wan2.2-TI2V-5B~\cite{wan22repo}, our bidirectional model has 7.009B parameters.
We retain the pretrained backbone weights and initialize control-block attention and feed-forward layers from the corresponding pretrained DiT blocks. The added camera-input patch weights, cross-view output projections, the backbone-to-control projection and all five control-to-backbone projections are zero-initialized, and other added modules are randomly initialized.
With the VAE and text encoder frozen, we jointly train all remaining modules for 30K steps on 85 hours of synchronized five-camera PAV videos using 160 NVIDIA A800 GPUs with a sequence-parallel size of 2.
Training clips follow a $7{:}2{:}1$ mixture of 480p/5s, 480p/10s, and 720p/10s videos.
World-scenario conditions remain clean and are always retained, while text conditioning is dropped with probability 0.2.
We use AdamW with the learning rate decaying from $10^{-5}$ to $10^{-6}$.
To adapt to different camera rigs, we separately fine-tune the 25K-step PAV checkpoint on the full nuScenes and Waymo training sets for 5K steps each.
For nuScenes, we use five camera views: front, front-left, front-right, back-left, and back-right, excluding the back-facing camera.

\paragraph{Causal model distillation.}
We perform causalization for 2.4K steps, followed by 800 steps of Causal CD, using a learning rate of $5\times10^{-6}$ for both stages.
Finally, we perform DMD for 1.5K steps on 5-second clips and a further 900 steps on 10-second clips, with learning rates of $4\times10^{-7}$ and $2\times10^{-7}$ for the fake model and the student, respectively.
All causal training stages use 480p videos and are conducted on 16 NVIDIA A800 GPUs with a context-parallel size of 4. Additional training details are provided in Appendix~\ref{sec:supp_implementation}.

\subsection{Main Results}
\begin{table}[t]
    \centering
    \caption{\textbf{Long-horizon generation fidelity on PAV.} We report pooled FVD across five camera views and 599 validation windows, evaluated on the first 50 and 100 future frames sampled from 10s generated videos at 10 Hz. Scores colored in red and orange indicate the best and second-best performance respectively.}
    \label{tab:pav_long_horizon}
    \setlength{\tabcolsep}{3pt}
    \renewcommand{\arraystretch}{1.08}
    \resizebox{\columnwidth}{!}{%
    \begin{tabular}{lcccc}
        \toprule
        Metric
        & Cosmos3 Transfer 
        & Cosmos3 Sim & \textbf{Ours (Bi.)} & \textbf{Ours (AR)} \\
        \midrule
        FVD$_{50}\downarrow$ & 58.942 & 53.121 & \cellcolor{best}26.258 & \cellcolor{second}38.516 \\
        FVD$_{100}\downarrow$& 60.131 & \cellcolor{second}53.047& \cellcolor{best}27.330 & 56.600 \\
        \bottomrule
    \end{tabular}%
    }
\end{table}

\paragraph{Visual quality.}
Fig.~\ref{fig:qualitative_comparison} shows that \ours generates sharper details than Cosmos 3.
Table~\ref{tab:three_dataset_comparison} compares five-camera generation on PAV, nuScenes, and Waymo.
Since camera placements and intrinsics differ across these datasets, we conduct comparisons separately on each dataset against baselines adapted to its camera configuration.
Baselines include two distinct OpenDWM models, CTSD-3.5 and UniMLVG~\cite{opendwm,chen2024unimlvg,ni2025maskgwm}; Cosmos3-Nano-Sim-Auto and Cosmos3-Nano-Transfer-Auto~\cite{nvidia2026cosmos3}; MagicDrive-V2 and OmniNWM~\cite{li2026omninwmomniscientdrivingnavigation} on nuScenes; and DFoT~\cite{song2025historyguidedvideodiffusion} results on Waymo.
Detailed evaluation protocols and additional qualitative results are provided in Appendices~\ref{app:evaluation_protocols} and~\ref{sec:additional_qualitative}, respectively.

Our bidirectional models achieve the lowest FID and FVD$_{16}$ on their respective benchmarks, reducing FVD$_{16}$ relative to the best baseline by 49.3\%, 50.9\%, and 46.4\% on PAV, nuScenes, and Waymo.
With four sampling steps per block, our autoregressive model achieves lower FID (2.991) and FVD$_{16}$ (21.324) than both Cosmos3 variants on PAV.
On temporal consistency, our bidirectional models also lead in generated-video ReID on nuScenes and Waymo, and achieve the lowest FVMD on PAV and nuScenes.
For controllability, they obtain the highest measured 3D mAP on nuScenes and Waymo (18.13 and 30.41, respectively) and the lowest mATE on Waymo (0.773\,m).
These gains complement their visual quality with stronger temporal identity preservation and object-condition following.

\paragraph{Long-horizon video generation.}
Table~\ref{tab:pav_long_horizon} evaluates ten-second PAV videos using FVD computed over the first five seconds and ten seconds sequence.
Our bidirectional model performs best in both settings, achieving a full-sequence FVD of 27.330, a 48.5\% reduction over the strongest baseline.
Our four-step autoregressive model ranks second in early 5 seconds fidelity and achieves a full-sequence FVD of 56.600, comparable to Cosmos3-Sim and Cosmos3-Transfer.

\subsection{Ablation Studies}

\begin{table}[t]
    \centering
    \caption{\textbf{Effect of distillation stages.}
    Time denotes the inference time cost on a single NVIDIA A800 GPU.}
    \label{tab:ablation_distillation}
    \setlength{\tabcolsep}{3pt}
    \renewcommand{\arraystretch}{1.08}
    \resizebox{\columnwidth}{!}{%
    \begin{tabular}{lcccccc}
        \toprule
        Training stage & Resolution & CFG & Steps
        & FID$\downarrow$ & FVD$_{16}\downarrow$ & Time (s)$\downarrow$ \\
        \midrule
        Bidirectional model & $1280{\times}704$ & 5 & 50 & 2.417 & 17.923 & $\sim$1721 \\
        \midrule
        Stage I student       & $832{\times}480$ & 1 & 50 & 4.578 & 36.803 & $\sim$880 \\
        Stage II student      & $832{\times}480$ & 1 & 4 & 12.135 & 79.626 & $\sim$137 \\
        Final student         & $832{\times}480$ & 1 & 4 & 2.991 & 21.324 & $\sim$130 \\
        \bottomrule
    \end{tabular}%
    }
\end{table}

\begin{table}[t]
    \centering
    \caption{\textbf{Effect of different conditions.} Ablation results on 599 PAV validation cases using our autoregressive model. Each condition is removed at inference time. WS denotes world-scenario.}
    \label{tab:conditioning_ablation}
    \setlength{\tabcolsep}{3pt}
    \renewcommand{\arraystretch}{1.15}
    \resizebox{\columnwidth}{!}{%
    \begin{tabular}{lcccccc}
\toprule
\makecell{Metric}
& \makecell{Baseline}
& \makecell{w/o\\Prompt}
& \makecell{w/o\\WS}
& \makecell{WS w/o\\Grid}
& \makecell{w/o\\Camera ID}
& \makecell{w/o\\GeoRay} \\
\midrule
        FID $\downarrow$
        & 2.991 & 3.153 & 15.535
        & 2.896 & 3.005 & 3.112 \\
        FVD$_{16}\downarrow$
        & 21.324 & 22.709 & 450.348
        & 32.723 & 21.278 & 23.110 \\
        \bottomrule
    \end{tabular}%
    }
\end{table}

\paragraph{Distillation stages.}
Table~\ref{tab:ablation_distillation} shows how successive stages enable few-step generation.
The final stage improves the four-step student's FID/FVD$_{16}$ from 12.135/79.626
to 2.991/21.324 without increasing the sampling budget.
Compared with the bidirectional model, the final student retains competitive fidelity
while achieving an approximately 13.2$\times$ speedup on a single A800 GPU.

\paragraph{Conditioning components.}
Table~\ref{tab:conditioning_ablation} identifies WS as the most influential condition:
removing it increases FID/FVD$_{16}$ from 2.991/21.324 to 15.535/450.348.
Removing the grid slightly improves FID but worsens FVD$_{16}$ to 32.723,
highlighting its contribution to video-level fidelity.
Prompt and GeoRay conditioning also improve both metrics, whereas removing Camera~ID
has little effect on these aggregate scores.

\section{Applications}
\label{sec:applications}

\begin{figure}[t]
    \centering
    \includegraphics[width=\linewidth]{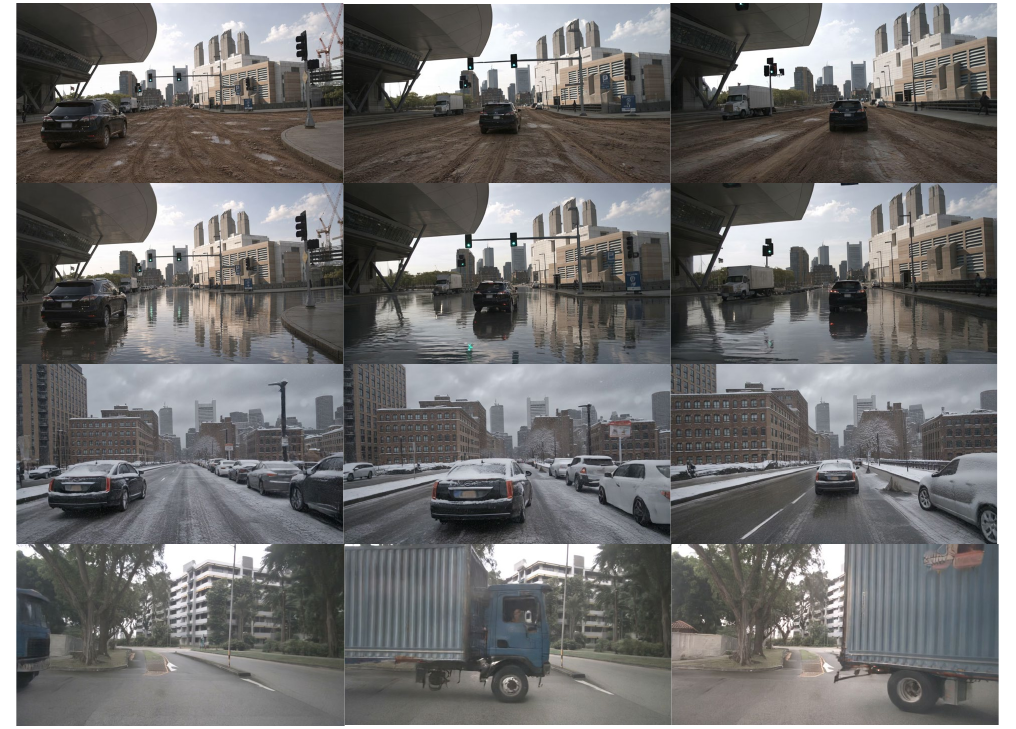}
    \caption{\textbf{Rare and safety-critical scenarios.} Rare driving scenarios (top two examples) and safety-critical scenarios (bottom two examples) generated by \ours, highlighting its potential for autonomous driving data synthesis.}
    \label{fig:Rare-cases}
\end{figure}

To demonstrate the practical utility of \ours as a generative foundation for autonomous driving, we develop three representative applications: controllable synthesis of rare and safety-critical scenarios, video generation from novel viewpoints, and real-time video synthesis.
Together, these applications span data creation and interactive simulation, providing flexible support for the development and evaluation of autonomous driving algorithms.

\begin{figure}[t]
  \centering
  \includegraphics[width=\linewidth]{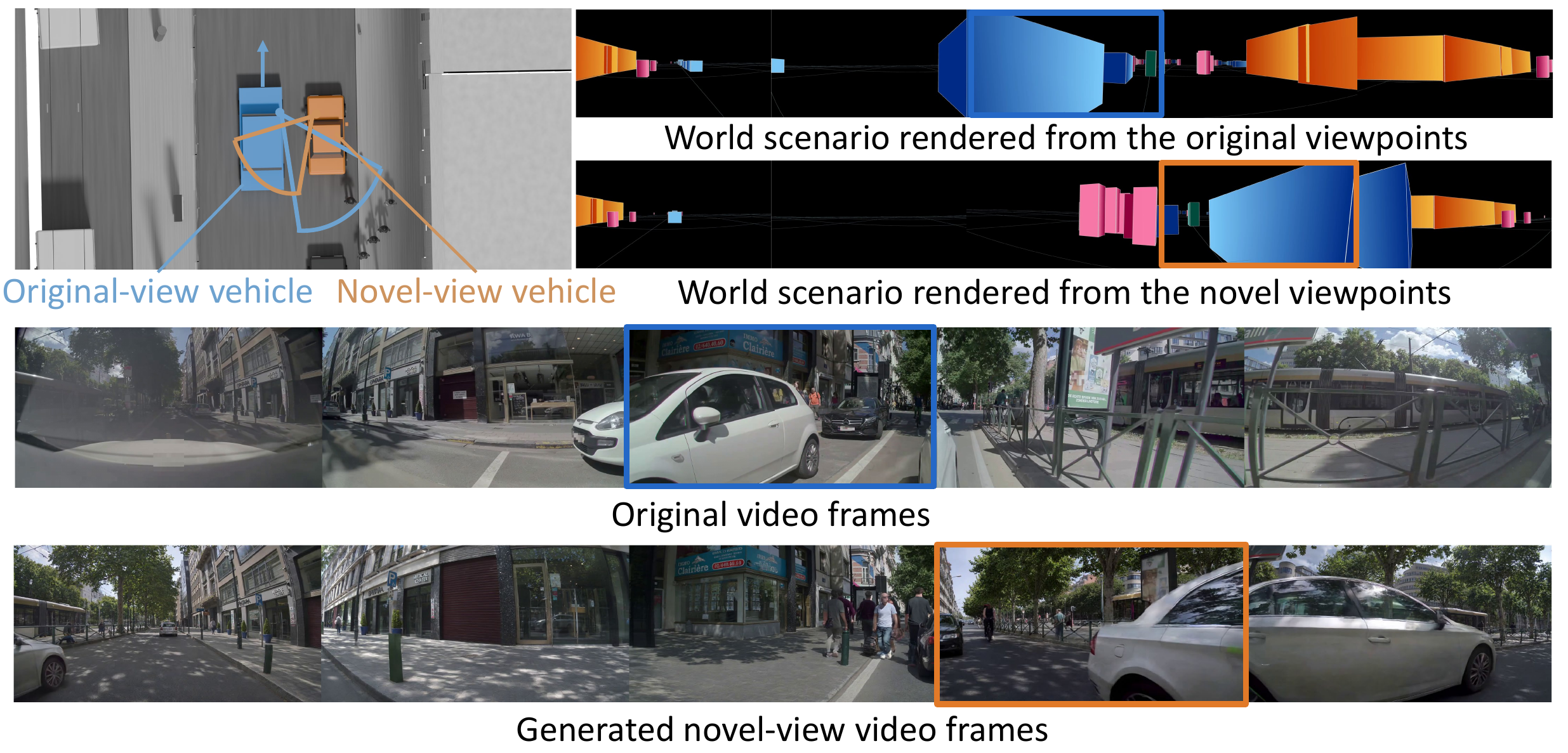}
  \caption{\textbf{Alternative-vehicle viewpoint generation.}
  Top: approximate scene, selected camera views and world scenarios; bottom rows: source video, and generated target views.
  Blue/orange boxes highlight the source rear-right/target rear-left cameras.}
  \label{fig:alternative_viewpoint}
\end{figure}

\subsection{Rare and Safety-Critical Scenario Synthesis}

Rare and safety-critical scenarios are essential for training and evaluating autonomous driving systems, yet their low frequency and potential risks make large-scale real-world collection impractical.
We use \ours to transform ordinary driving recordings into controlled long-tail scenarios.
Specifically, GPT Image 2~\cite{openai2026gptimage2} edits the initial observations to introduce rare road conditions, such as flooded and muddy surfaces, while GPT-6 Astra~\cite{openai2026gpt6astra} modifies the temporally aligned world-scenario conditions to create dynamic hazards, such as vehicle cut-ins and pedestrian crossings.
\ours then rolls out the edited scenes as synchronized five-camera videos, preserving the specified appearance or interaction over time.
As illustrated in Fig.~\ref{fig:Rare-cases}, this workflow produces diverse counterfactual scenarios from existing driving data.

\subsection{Novel-View Video Generation}

We enable alternative-viewpoint driving video generation through an agent-assisted reconstruction and rendering workflow. Given recorded multi-camera videos and aligned world-scenario conditions, an agent constructs and refines an approximate scene in Blender, then places a virtual camera rig at the target vehicle pose. The rendered geometric references and source observations guide the synthesis of five target-view initial frames. Conditioned on these frames and the world-scenario conditions projected into the target views, \ours generates synchronized five-camera videos, enabling counterfactual exploration beyond the recorded viewpoints.

Figure~\ref{fig:alternative_viewpoint} illustrates a moving recording vehicle passing a stationary target vehicle. The target-view observations are generated rather than paired real-camera recordings.

\subsection{Real-time Multi-Camera Generation}
\begin{figure}[t]
    \centering
    \includegraphics[width=\linewidth]{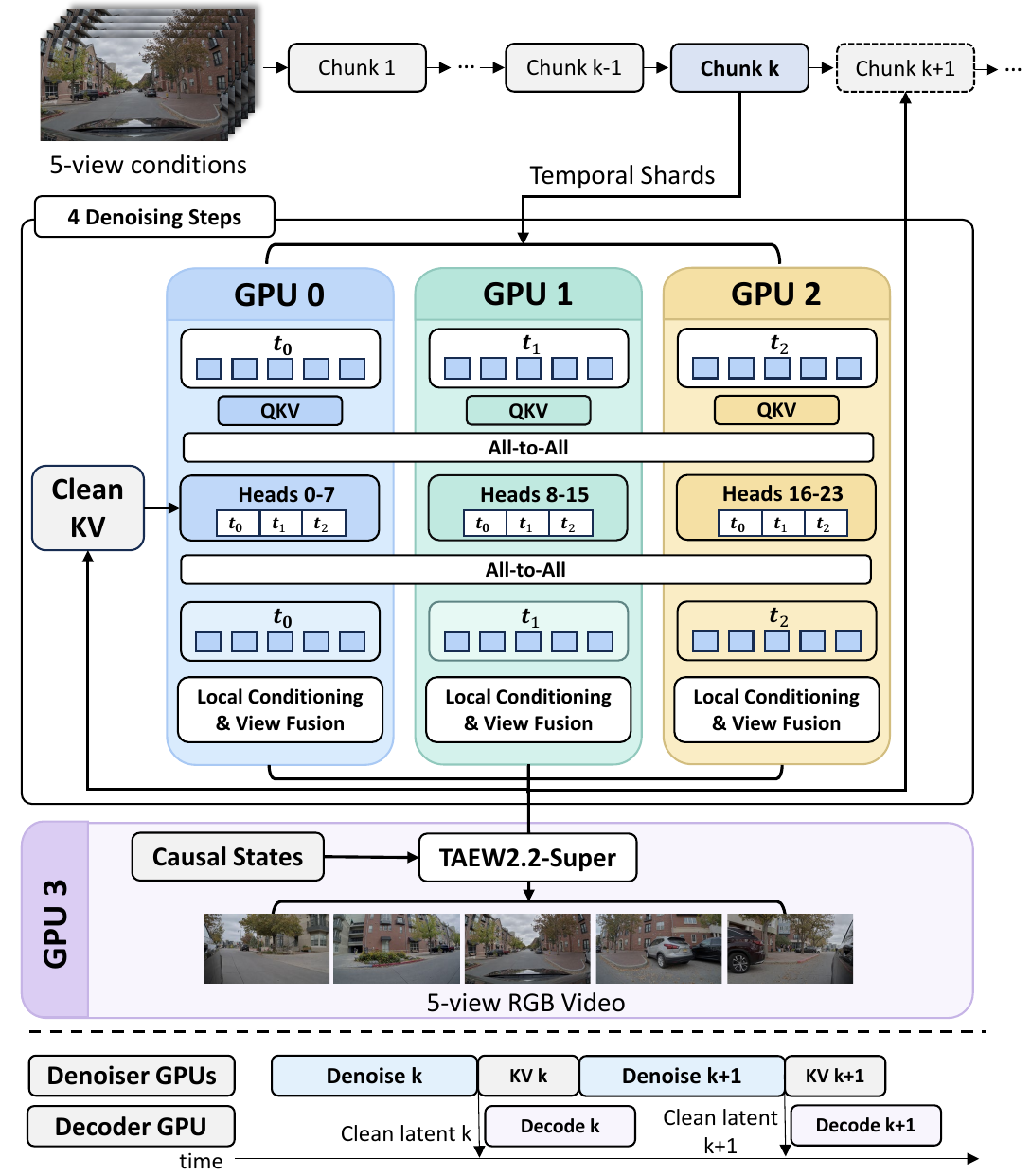}
    \caption{\textbf{Overview of our real-time inference pipeline}, combining three-GPU sequence-parallel denoising with VAE decoding on a dedicated GPU. Each chunk contains 12 frames per camera and the end-to-end latency is about 1s, measured from conditioning-input availability to completion of decoding for all five views.}
    \label{fig:realtime_simulation}
\end{figure}

Interactive driving simulation requires visual observations to be generated with sufficiently low latency to respond to changing conditions.
As illustrated in Fig.~\ref{fig:realtime_simulation}, we deploy the causal generator with chunk-wise autoregressive rollout and reuse the key-value cache of completed history chunks, avoiding repeated computation over previously generated observations, and we use TAEW2.2-Super~\cite{BoerBohan2025TAEHV} to speed up decoding.
Combined with GPU parallel inference, \ours jointly generates five synchronized camera streams at a resolution of $832\times480$ per view, achieving real-time 10 FPS sampling on four NVIDIA A800 GPUs.
This capability allows \ours to serve as a responsive visual generation backend for interactive simulation and closed-loop policy evaluation.

\section{Conclusion}
\label{sec:conclusion}

We presented \ours, a unified framework for developing high-fidelity bidirectional and real-time causal multi-camera driving world models from a pre-trained video model.
Evaluations across three datasets and multiple applications demonstrate its generation quality, controllability, and versatility.
We will release our models to support future research in data generation and interactive simulation.

{
\small
\bibliographystyle{ieeenat_fullname}
\bibliography{references}
}

\clearpage
\twocolumn[
  \centering
  {\Large \textbf{Appendix}}\par
  \vspace{1.0em}
]
\appendix
This appendix provides additional implementation details, evaluation protocols, and experimental results for \ours.

Section~\ref{sec:supp_implementation} describes data processing and conditioning, architecture specifications, and the training and distillation procedures.

Section~\ref{app:evaluation_protocols} details the evaluation datasets, camera configurations, temporal sampling, and metrics.

Section~\ref{sec:additional_qualitative} presents additional multi-camera video generations and qualitative examples under edited appearance conditions.

Section~\ref{sec:additional_evaluation_results} reports cross-view detection consistency and detailed controllability results.

\section{Additional Implementation Details}
\label{sec:supp_implementation}

\subsection{Data Processing and Condition Construction}
\label{sec:supp_data}

\begin{figure*}[t]
    \centering
    \includegraphics[
        width=\textwidth,
    ]{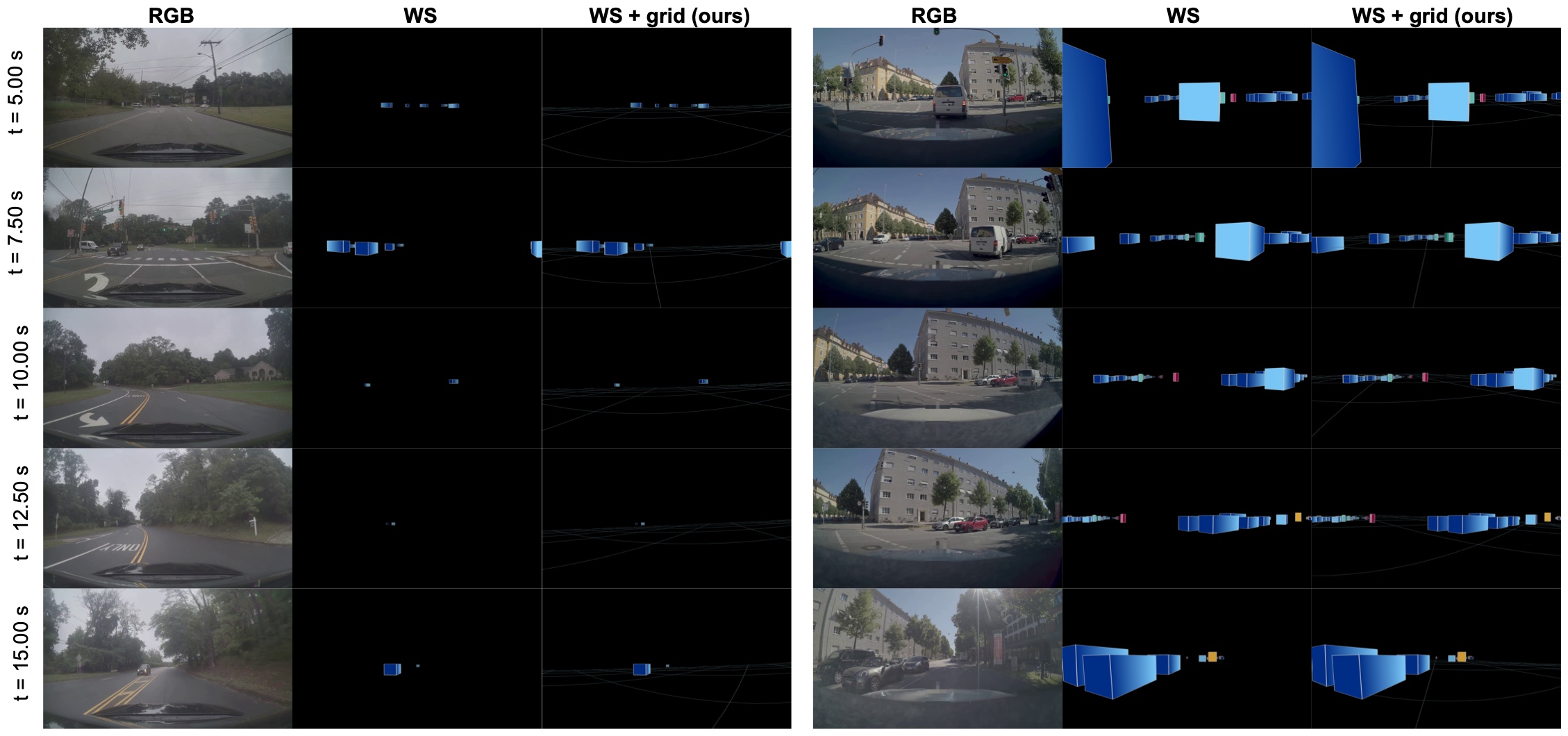}
    \caption{
        World-scenario representations for two driving scenes
        at five timestamps.
        Each triplet shows an RGB observation, a world-scenario
        rendering without the ground grid, and its counterpart
        augmented with our world-fixed ground grid.
    }
    \label{fig:supp_ws_comparison}
\end{figure*}

\begin{figure}[t]
    \centering
    \includegraphics[
        width=\linewidth,
    ]{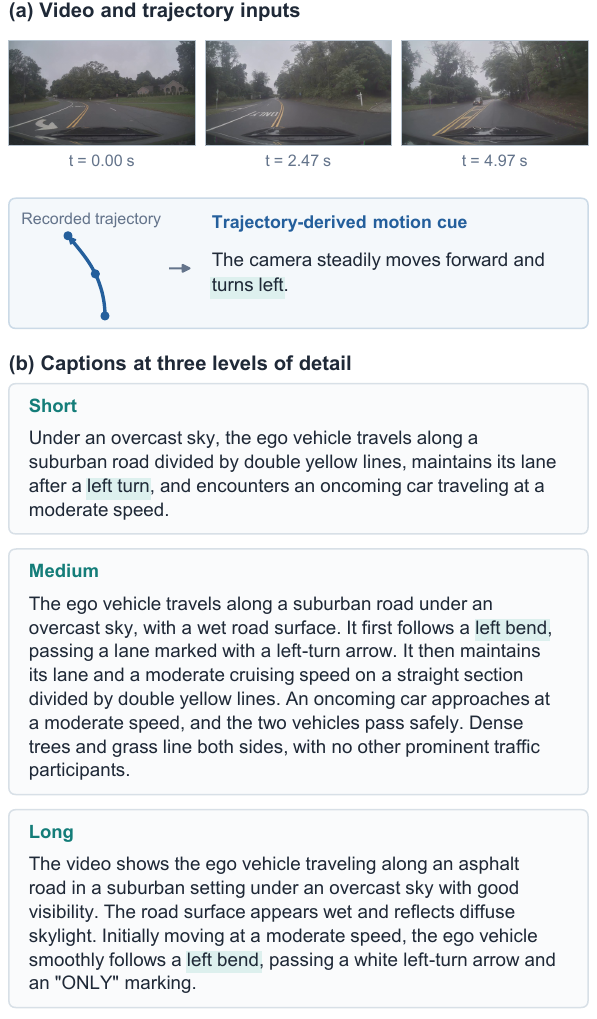}
    \caption{
        An example of trajectory-guided captioning.
        Three frames from a 5-second segment and a
        trajectory-derived motion cue support caption generation
        at three levels of detail.
        Highlighted phrases describe the ego vehicle's
        turning behavior.
        The long caption is excerpted for compactness.
    }
    \label{fig:supp_caption_annotation}
\end{figure}

\paragraph{World-scenario rendering.}
We augment the world-scenario representation with a static
reference grid anchored in world coordinates.
The grid orientation is determined from the initial ego heading,
and its spatial extent covers the ego trajectory and its
surrounding region.
Grid heights are estimated from nearby ego-trajectory heights
with an additional ground-height offset.
The resulting geometry is constructed once per clip and remains
fixed throughout rendering; only its projection and visible
subset change with the camera pose.
This construction provides approximate ground-geometry and
ego-motion cues without requiring a reconstructed terrain mesh.
The grid and traffic-participant cuboids are projected using
the same camera calibration and rendered together in each view.

\paragraph{Trajectory-guided captioning.}
We generate captions using Qwen3.6-27B~\cite{qwen3.6-27b}.
Each video is divided into non-overlapping 5-second segments.
For each segment, three frames are uniformly sampled in temporal
order and resized while preserving their aspect ratios,
with the longer side capped at 512 pixels.
Motion annotations within the same interval are aggregated
into a concise textual cue describing the ego vehicle's
movement and turning behavior.
The sampled frames, motion cue, and captioning instruction
are jointly provided to the vision-language model.

The model produces three caption variants with different
levels of detail: a short summary, a medium-length description,
and a detailed description.
The instruction emphasizes the driving environment,
ego behavior, surrounding traffic participants, and their
interactions.
Descriptions are required to remain grounded in visible
evidence and avoid unsupported claims about locations,
precise speeds, or distances.
Caption generation uses a sampling temperature of 0.5.

\paragraph{Captioning instruction example.}
\begin{quote}
You are given temporally ordered images from a front-facing
driving camera and a motion cue derived from the recorded
trajectory.

Motion cue: The ego vehicle moves forward and turns slightly left.

Describe the driving scene, ego behavior, surrounding traffic
participants, and their interactions.
Include relevant road conditions, visibility, traffic elements,
and changes over time.
Describe only what is visible or strongly supported by the inputs.
Use qualitative motion descriptions when precise measurements
are unavailable, and do not invent locations, identities,
exact distances, or speeds.

Return a JSON object with three fields:
``short'' for a concise summary,
``medium'' for a description of three to five sentences,
and ``long'' for a detailed paragraph.
\end{quote}

\subsection{Architecture Specifications}
\label{sec:supp_architecture}

Table~\ref{tab:architecture_specs} summarizes the architecture
of \ours.
The bidirectional and causal models share the same network
dimensions; their temporal attention and training procedures
are described in the main paper.

\begin{table}[t]
    \centering
    \small
    \setlength{\tabcolsep}{5pt}
    \begin{tabular}{lc}
        \toprule
        Component & Specification \\
        \midrule
        Backbone transformer blocks & 30 \\
        Hidden dimension & 3072 \\
        Attention heads & 24 \\
        Feed-forward dimension & 14336 \\
        Latent channels & 48 \\
        Spatial VAE compression & $16\times$ \\
        Latent patch size $(T,H,W)$ & $(1,2,2)$ \\
        Camera-ID embedding dimension & 6 \\
        Ray encoder dimensions & $7\rightarrow64\rightarrow64$ \\
        Global camera encoder dimensions
            & $16\rightarrow64\rightarrow64$ \\
        Geometry conditioning channels & 26 \\
        Expanded patch input channels & 80 \\
        Control blocks & 5 \\
        Control injection layers & 0, 7, 14, 21, 28 \\
        \bottomrule
    \end{tabular}
    \caption{Architecture specifications of \ours. Control injection layers use zero-based indexing. The expanded patch input comprises 48 video-latent, 6 camera-ID, and 26 geometry-conditioning channels.}
    \label{tab:architecture_specs}
\end{table}

\paragraph{Camera geometry encoding.}
The per-location geometry input contains seven values:
a three-dimensional ray direction, a three-dimensional
Pl\"ucker moment, and a validity indicator.
Two $1\times1$ convolutional layers with SiLU activations
map these inputs to 64-dimensional features.
A separate MLP encodes a 16-dimensional global camera
descriptor comprising the camera origin, forward and up
directions, normalized principal point, four boundary-ray
angles, and a camera-model identifier.
The resulting global feature is broadcast over the spatial
grid and added to the local ray features.
A final $1\times1$ projection produces 26 conditioning channels,
with invalid locations masked out.

For a fixed camera rig, the geometry features are computed
once and broadcast across latent timesteps.
Together with the camera-ID embeddings, they are concatenated
with the video latents before patch embedding.
The geometry encoder retains its default initialization,
while the patch-embedding weights corresponding to the
newly added conditioning channels are initialized to zero.

\subsection{Bidirectional Training and Dataset Adaptation}
\label{sec:supp_bidirectional_training}

\paragraph{Optimization and noise sampling.}
We use AdamW with $\beta_1=0.9$, $\beta_2=0.999$, and
$\epsilon=10^{-8}$.
Training uses BF16 precision, gradient checkpointing, and
DeepSpeed ZeRO-2, while the prediction error and its reduction
are computed in FP32 for numerical stability.
The Wan flow-matching scheduler defines 1,000 discrete noise
levels with a shift parameter of 5.
At each training iteration, we uniformly sample a schedule
index and use its corresponding noise level to construct
the noisy input.
Uniform sampling thus applies to the discrete indices
rather than directly to continuous noise levels.
The mean squared prediction error is further scaled by
the scheduler's timestep-dependent training weight,
which emphasizes intermediate noise levels.

\paragraph{Dataset adaptation and geometric alignment.}
For each target dataset, we specify the selected camera views,
their model identifiers, and the cross-view attention
neighborhood, and construct geometric conditions from
the corresponding camera calibrations.
Camera ordering is kept consistent across RGB videos,
world-scenario renderings, and geometric conditions.
RGB observations and world-scenario renderings undergo
consistent resizing and center cropping.
To maintain geometric alignment, we map latent-grid cell
centers back through these image transformations to the
original calibration coordinates and construct camera rays
using the corresponding camera model.
This procedure accounts for dataset-specific image dimensions,
intrinsic parameters, and camera poses, allowing the same
network architecture to accommodate heterogeneous camera rigs.

\subsection{Causalization and Distillation}
\label{sec:supp_distillation}

\paragraph{Temporal chunk configuration.}
We partition each multi-camera latent sequence along the
temporal dimension, using identical chunk boundaries
for all camera views.
The base chunk length is three latent frames.
The observed first-frame latent is included in the first
chunk, increasing its length to four latent frames.
A 49-frame video therefore produces 13 latent frames
partitioned into four chunks of lengths $(4,3,3,3)$.
The same partitioning rule is applied to the 26 latent frames
of a 101-frame video.
Any final remainder shorter than the base chunk length
is merged into the preceding chunk.
This convention is used consistently for training masks
and autoregressive rollout.

\paragraph{Chunk-wise noise sampling.}
Causalization and causal consistency distillation use
a mixture of three noise-assignment modes.
In the \emph{constant-noise} mode, all temporal chunks
receive the same noise level.
In the \emph{nondecreasing-noise} mode, noise levels are
ordered along the temporal axis, so later chunks receive
noise levels no lower than those of earlier chunks.
In the \emph{clean-prefix} mode, a history prefix is explicitly
assigned zero noise, while the remaining sequence contains
noisy chunks.
These modes are selected with probabilities $0.1$, $0.8$,
and $0.1$, respectively.

Corresponding temporal chunks share the same noise level
across camera views, while Gaussian noise entries are
sampled independently.
The observed first-frame latent of every camera remains
clean under all three modes.
This mixture exposes the model to different combinations
of noisy context and clean history.

\paragraph{Consistency schedule and EMA.}
Causal consistency distillation maps sampled positive noise
levels to the four-step schedule $(1.0,0.75,0.5,0.25)$.
Each scheduled level is paired with the next lower level,
with zero as the endpoint after $0.25$.
Entries already assigned zero noise remain unchanged.
The EMA target uses a decay coefficient of $0.99$.

The same four positive noise levels are used for student
sampling, with four denoising steps applied to each temporal
chunk.
After a chunk is generated, an additional zero-noise forward
pass updates its clean-history KV cache.
This cache-update pass is separate from the four denoising
steps and contributes additional inference computation.

\paragraph{DMD scoring and optimization.}
For DMD scoring~\cite{yin2024dmd}, an integer timestep is sampled uniformly
from $\{0,\ldots,999\}$, clamped to $[20,980]$, and divided
by $1000$ to obtain the scoring noise level.
Clamping retains the probability mass accumulated at the
two boundaries.
The scoring noise level is shared across the generated
multi-camera sequence, while the observed reference entries
remain clean.

The student and fake model are updated at a $1{:}1$ ratio.
Only their control branches are optimized during DMD;
their remaining parameters and all parameters of the
bidirectional teacher are frozen.
Training proceeds from 5-second clips to 10-second clips,
with the longer-window stage initialized from the
shorter-window stage.

\section{Evaluation Protocols}
\label{app:evaluation_protocols}

\subsection{Benchmarks and Camera Selection}

We evaluate each dataset separately using a fixed set of five cameras. PAV~\cite{nvidia2025pav} contains 599 evaluation windows from 341 source scenes. nuScenes~\cite{caesar2020nuscenes} contains 150 evaluation scenes. Waymo~\cite{sun2020waymo} contains 199 scenes. All methods use the same matched cohort.

The PAV cameras are \texttt{front\_wide}, \texttt{cross\_right}, \texttt{rear\_right}, \texttt{rear\_left}, and \texttt{cross\_left}. For nuScenes, we use \texttt{CAM\_FRONT}, \texttt{CAM\_FRONT\_RIGHT}, \texttt{CAM\_BACK\_RIGHT}, \texttt{CAM\_BACK\_LEFT}, and \texttt{CAM\_FRONT\_LEFT}. For Waymo, we use the front, front-right, side-right, side-left, and front-left physical cameras. 

\subsection{Temporal Sampling and Visual Quality}

Short-horizon evaluation uses 16 future physical times, $\mathcal{T}=\{0.1,0.2,\ldots,1.6\}\,\mathrm{s}$, relative to the conditioning time; the input frame at $t=0$ is excluded. Generated frames are selected using the recorded generation time axis, and real frames are matched by their acquisition timestamps. 

We report FID~\cite{heusel2017fid} using 2,048-dimensional Inception features and FVD$_{16}$~\cite{unterthiner2018fvd} using the frozen OpenDWM/TATS I3D implementation with 400-dimensional features. Both use the same 16 future times. Images undergo the fixed Inception preprocessing for FID; FVD bilinearly resizes each frame to $224\times224$ and normalizes it to $[-1,1]$. Our evaluation uses TorchMetrics~1.6.3 and torch-fidelity~0.3.0 where applicable. 

Each camera of one evaluated window contributes one clip to FVD and 16 images to FID. PAV therefore contains 2,995 clips and 47,920 images, nuScenes contains 750 clips and 12,000 images, and Waymo contains 995 clips and 15,920 images per method. We pool the five cameras' features before computing FID/FVD.

Long-horizon PAV experiments are reported separately: FID$_{100}$ uses all 100 future frames, while split FVD$_{50}$ uses frames 1--50, corresponding to $0.1$--$5.0$\,s at 10\,Hz. 

\subsection{Temporal Consistency}

We evaluate temporal object identity with ReID and motion-distribution fidelity with FVMD~\cite{liu2024fvmd}. ReID uses frozen vehicle and pedestrian identity encoders from the WorldLens~\cite{liang2026worldlens} implementation. Ground-truth tracks and calibrated projections determine object crops; generated-image confidence does not select the evaluation denominator. Object cropping is internal to this object-level metric and is distinct from cropping the full-frame reference image.

For track $o$ with normalized identity features $\mathbf{z}_{o,t}$ at $n_o$ eligible observations, the all-pair identity score is
\begin{equation}
S_o=\frac{1}{n_o(n_o-1)}\sum_{t\ne s}\mathbf{z}_{o,t}^{\mathsf T}\mathbf{z}_{o,s}.
\end{equation}
We follow the released code's all-nondiagonal-pair statistic. 

FVMD uses the frozen PIPs++~\cite{zheng2023pointodyssey} tracking and motion-feature pipeline: 400 points, 16 tracking iterations, $256\times256$ bilinear image preprocessing, and concatenated velocity/acceleration histogram features of dimension 1,024. We estimate a separate generated-versus-real motion distribution for each camera and report the arithmetic mean of the five camera distances.

\subsection{Controllability}

We assess controllability using frozen image-based perception models. The same labeled timestamps, camera selection, class mapping, and evaluator are used across methods within each dataset. These scores measure preservation of scene conditions and are not independent per-camera 3D consistency metrics.

For nuScenes, evaluation uses ten classes and 300 common labeled timestamps from 150 scenes. We report center-distance mAP and mean translation error (mATE) from each evaluated sampling configuration's own predictions.

For Waymo, the frozen CoIn3D evaluator uses the vehicle, pedestrian, and cyclist classes on the 199 scenes. We report adapted center-distance AP and nuScenes-style mATE. Class sets and evaluators differ across datasets, so absolute scores are not compared across datasets. 

\section{Additional Qualitative Results}
\label{sec:additional_qualitative}

\begin{figure*}[p]
    \centering
    \includegraphics[width=0.9\textwidth]{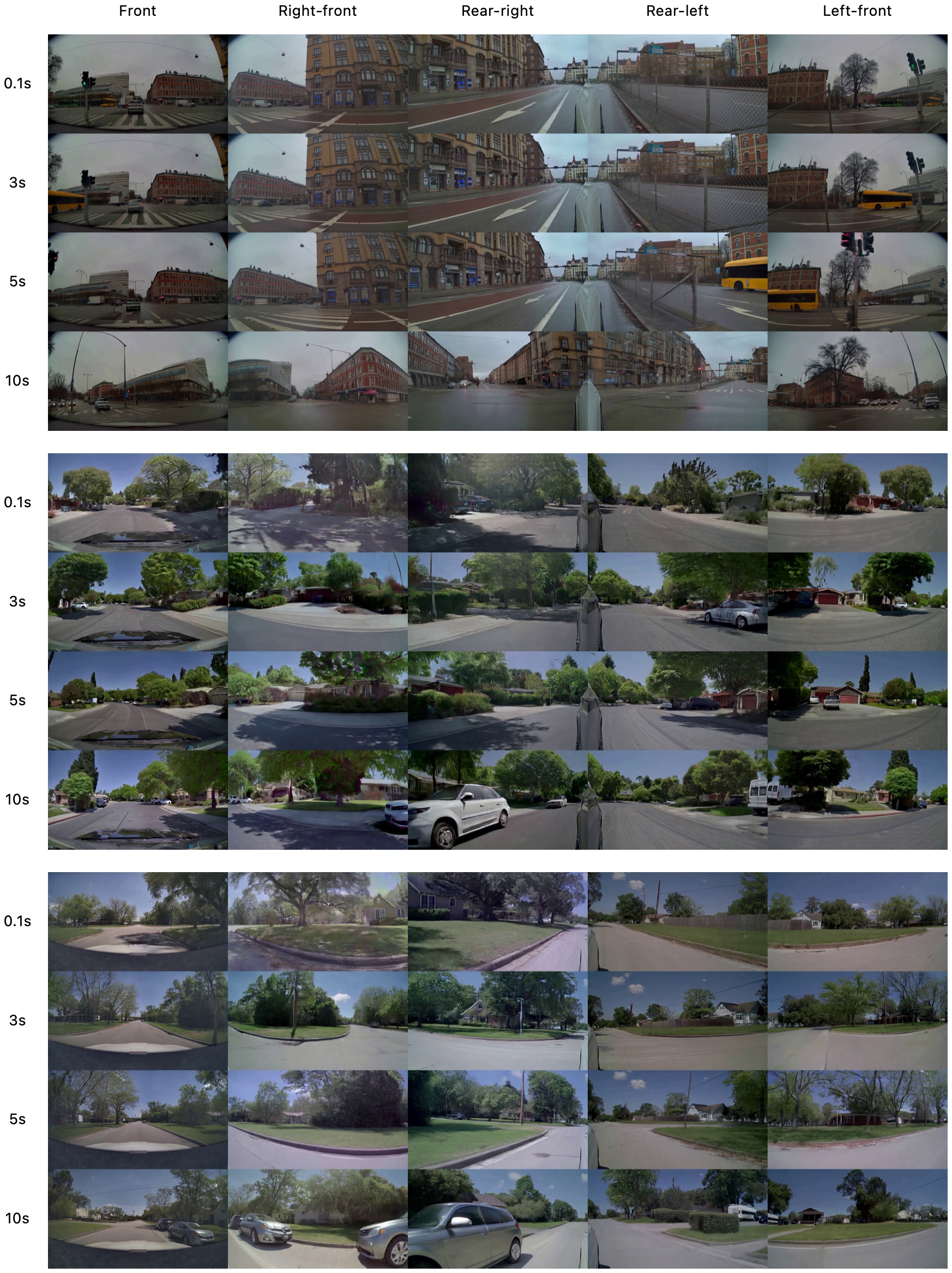}
    \caption{Five-camera generations by Ours (Bi.) on the
    PAV validation set.}
    \label{fig:supp_pav_bi_1}
\end{figure*}

\begin{figure*}[p]
    \centering
    \includegraphics[width=0.9\textwidth]{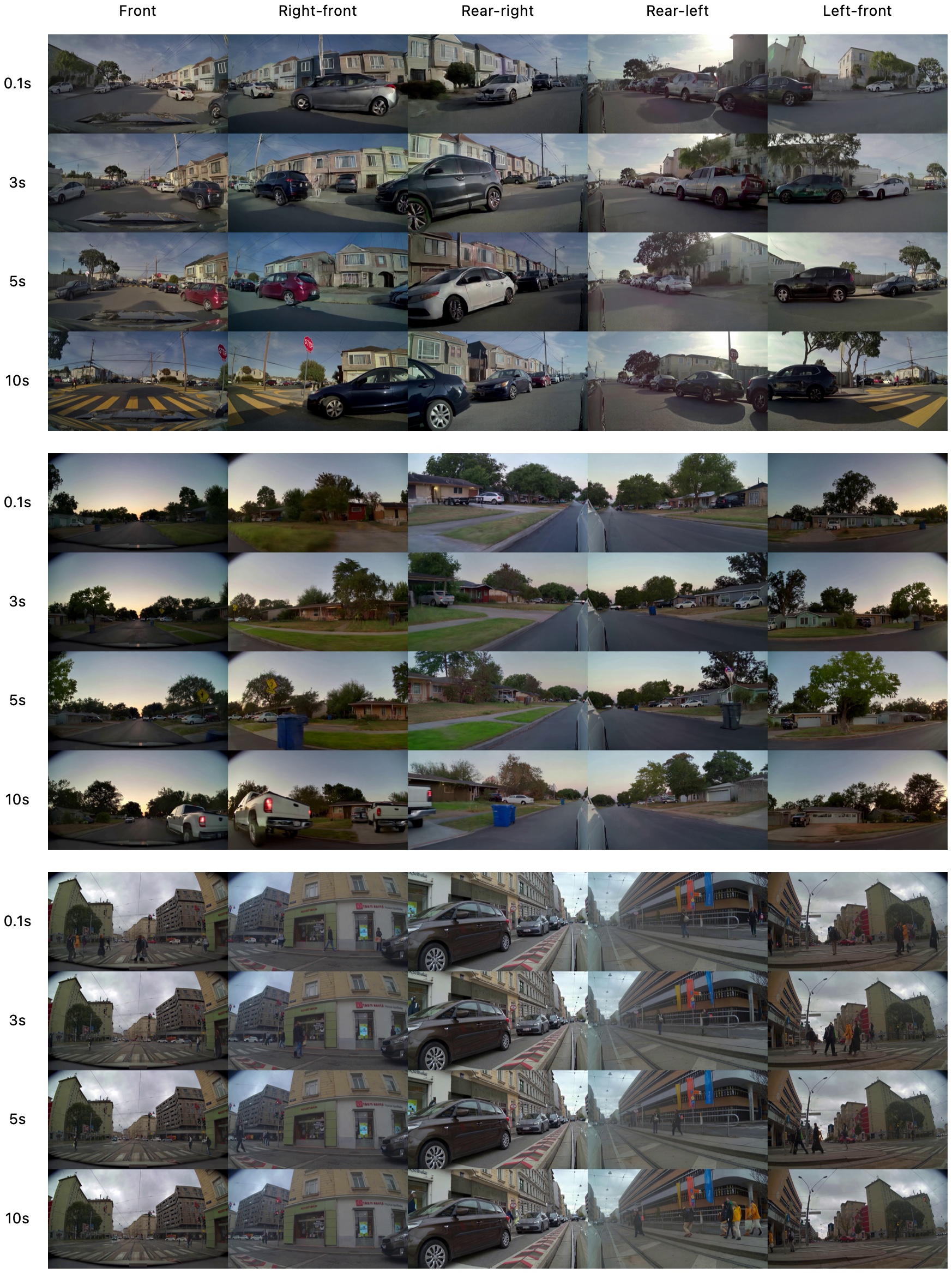}
    \caption{Additional five-camera generations by Ours (Bi.)
    on the PAV validation set.}
    \label{fig:supp_pav_bi_2}
\end{figure*}

\begin{figure*}[p]
    \centering
    \includegraphics[width=0.85\textwidth]{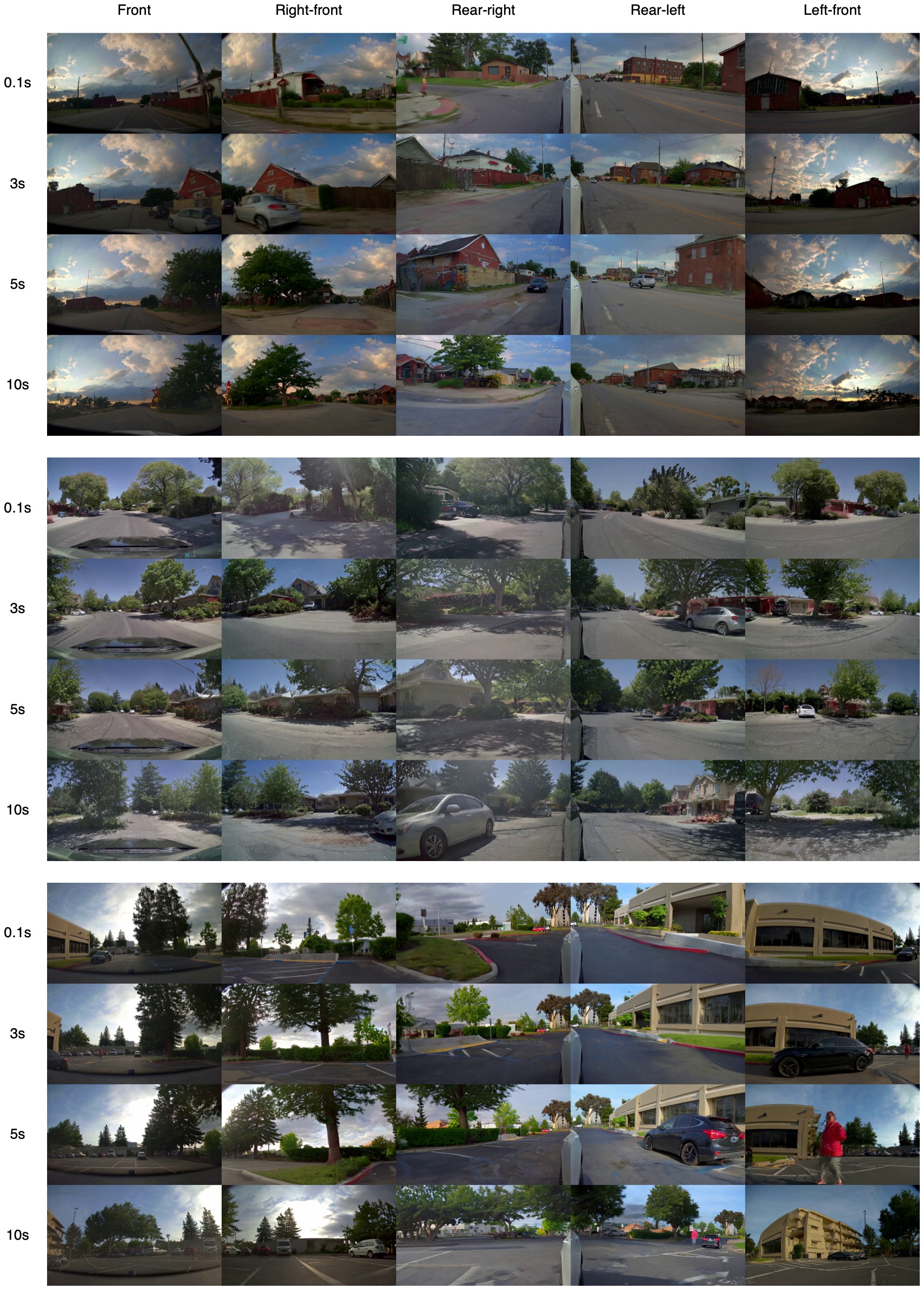}
    \caption{Five-camera generations by Ours (AR) on the
    PAV validation set.}
    \label{fig:supp_pav_ar_1}
\end{figure*}

\begin{figure*}[p]
    \centering
    \includegraphics[width=0.85\textwidth]{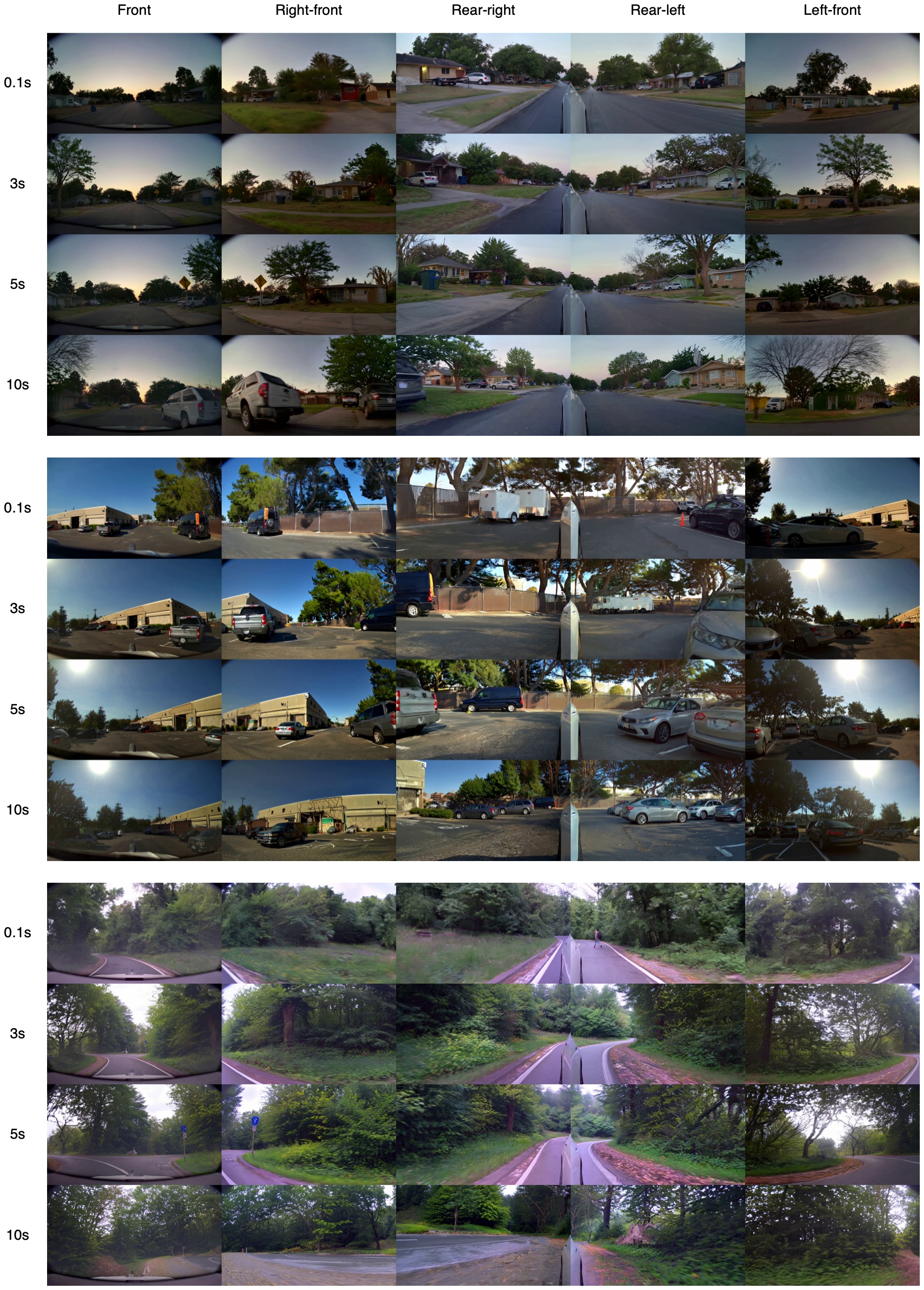}
    \caption{Additional five-camera generations by Ours (AR)
    on the PAV validation set.}
    \label{fig:supp_pav_ar_2}
\end{figure*}

\begin{figure*}[p]
    \centering
    \includegraphics[width=0.9\textwidth]{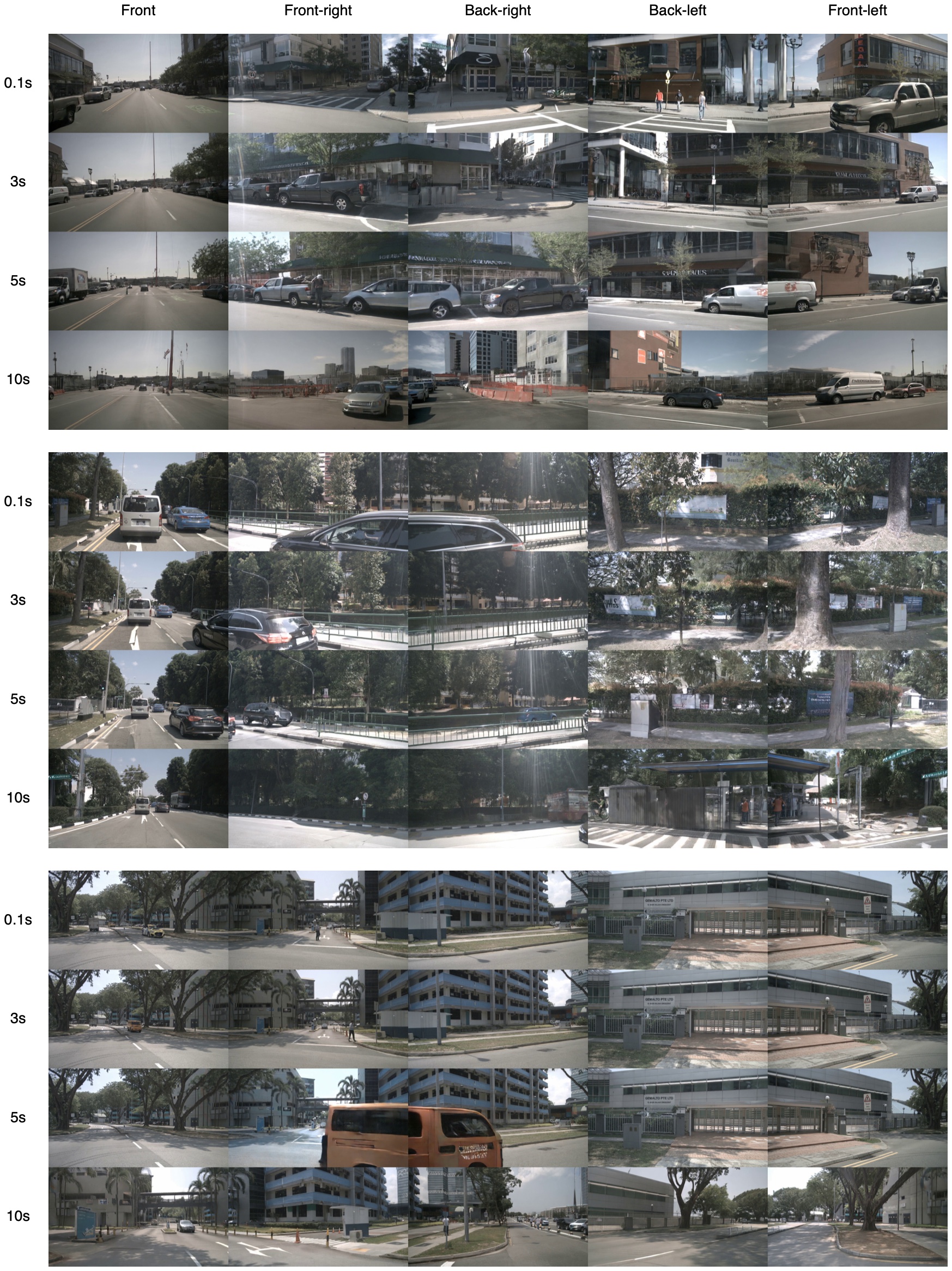}
    \caption{Five-camera generations by Ours (Bi.) on the
    nuScenes validation set.}
    \label{fig:supp_nus_bi}
\end{figure*}

\begin{figure*}[p]
    \centering
    \includegraphics[width=0.9\textwidth]{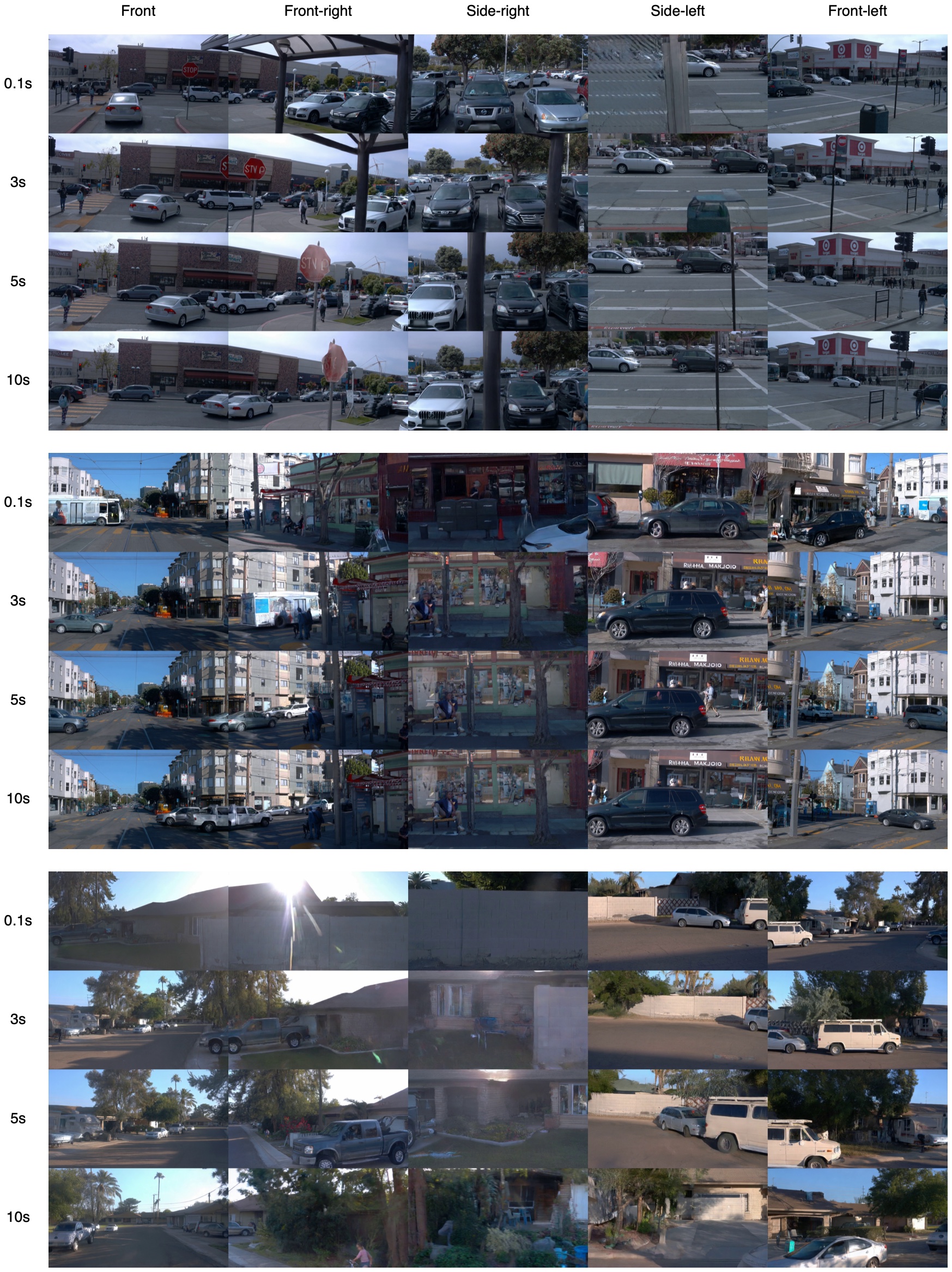}
    \caption{Five-camera generations by Ours (Bi.) on the
    Waymo validation set.}
    \label{fig:supp_waymo_bi}
\end{figure*}

We present additional five-camera video generations on the
PAV, nuScenes, and Waymo validation sets.
Figures~\ref{fig:supp_pav_bi_1}--\ref{fig:supp_pav_bi_2}
show results from our bidirectional (Bi.) model on PAV,
while Figures~\ref{fig:supp_pav_ar_1}--\ref{fig:supp_pav_ar_2}
show results from our autoregressive (AR) model.
Figures~\ref{fig:supp_nus_bi} and~\ref{fig:supp_waymo_bi}
present Bi results on nuScenes and Waymo, respectively.
Each figure contains three examples, with five synchronized
camera views shown at $0.1$, $3$, $5$, and $10$ seconds.
Images are JPEG-compressed for file-size efficiency without changing their spatial resolution or field of view.

\begin{figure*}[p]
    \centering
    \includegraphics[width=0.85\textwidth]{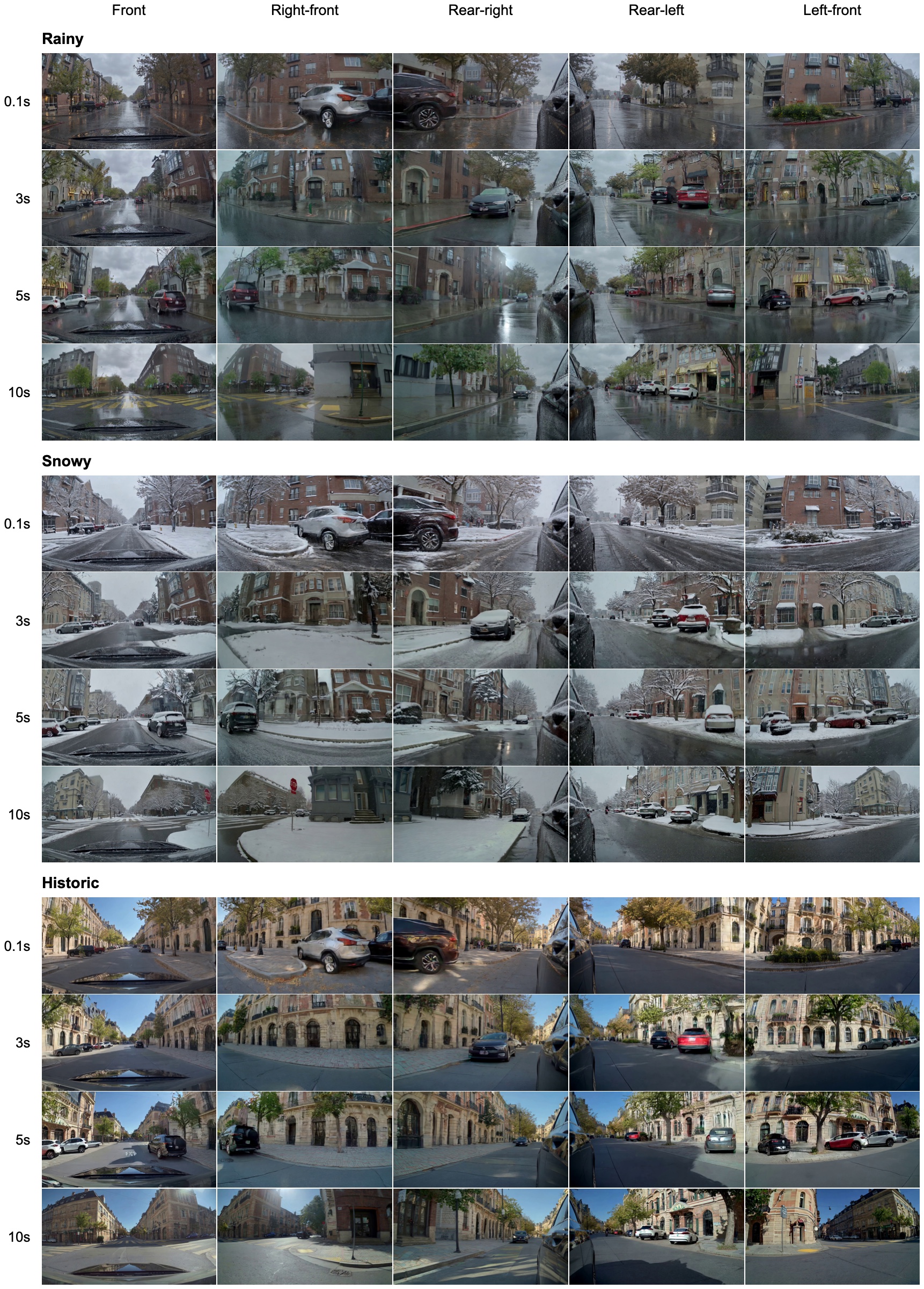}
    \caption{Video generations conditioned on first frames edited using GPT Image 2. All variants use the same underlying scene and WS conditioning.}
    \label{fig:supp_appearance_generalization_1}
\end{figure*}

\begin{figure*}[p]
    \centering
    \includegraphics[width=0.85\textwidth]{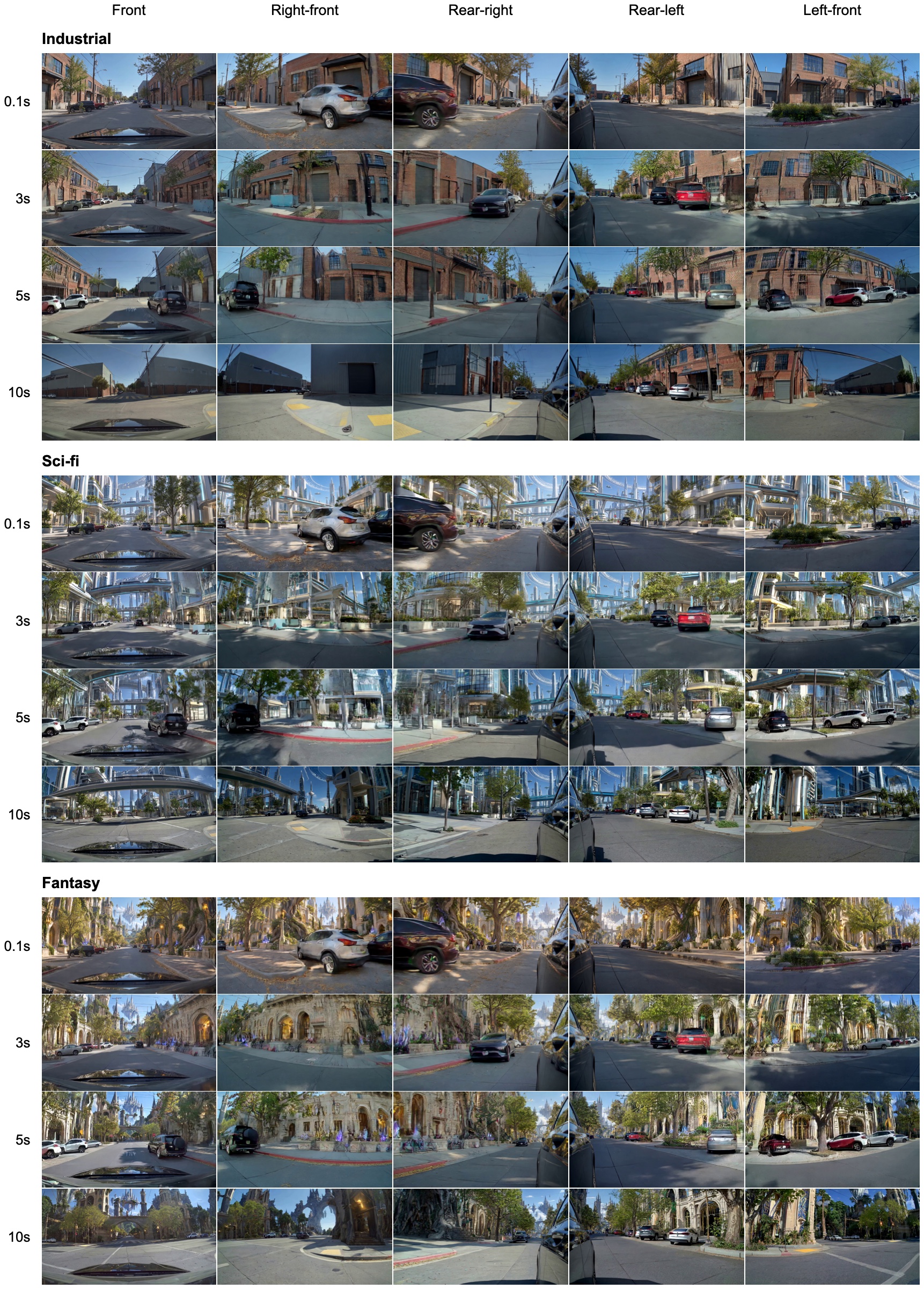}
    \caption{Additional video generations with edited first-frame appearances and unchanged WS conditioning.}
    \label{fig:supp_appearance_generalization_2}
\end{figure*}

We further provide qualitative examples of generalization
to edited appearance conditions in
Figures~\ref{fig:supp_appearance_generalization_1}
and~\ref{fig:supp_appearance_generalization_2}.
Starting from the same scene, we use GPT Image 2~\cite{openai2026gptimage2} to edit
the first-frame images into different weather conditions
and visual styles, including rain, snow, historic streets,
industrial environments, science fiction, and fantasy.
We then generate videos conditioned on the edited first-frame
images and corresponding text prompts, while keeping the
world-scenario (WS) conditioning unchanged.
These examples illustrate how the model responds to coordinated
changes in image and text conditioning under a fixed world scenario.

\clearpage

\clearpage

\clearpage

\clearpage

\clearpage

\clearpage

\clearpage

\clearpage

\section{Additional Evaluation Results}
\label{sec:additional_evaluation_results}
\subsection{Cross-view Consistency}
\label{sec:cross_view_consistency}

\paragraph{Evaluation setup.}
We assess GT-referenced cross-view detection consistency by
measuring whether the same object is detected in both views
and whether both predicted 3D centers are accurate relative
to the ground truth,
complementing the temporal consistency and condition-fidelity results in the main paper.
A frozen monocular detector processes each image independently: PGD R101~\cite{PGD} on nuScenes
and Cube R-CNN Outdoor DLA34~\cite{Omni3D} on Waymo and PAV.
We convert each prediction to world coordinates and use GT instance identities to associate
vehicle and pedestrian observations across cameras.
Within each camera, predictions are assigned to GT by category and maximum-cardinality,
then maximum-IoU 2D matching, using score $\geq0.05$ and IoU $\geq0.3$.

\paragraph{Evaluation windows.}
We process all 150 nuScenes windows from 150 scenes, all 199 windows from Waymo, and all 599 PAV windows from 341 source scenes.
For cross-view evaluation, a ground-truth (GT) pair consists of the same annotated object at the same sampled time in two camera views.
A pair is eligible only if it falls within every evaluated method's geometric field of view and has valid GT annotations at that time.
We fix the set of eligible pairs before inspecting any predictions from the generated videos.
Eligible pairs are available in 95/150 nuScenes, 149/199 Waymo, and 421/599 PAV windows, yielding 335, 4,048, and 16,674 eligible cross-view GT pairs, respectively.
And the 421 eligible PAV windows span 276 source scenes.
For each source scene, we aggregate eligible pairs across its
evaluated windows before computing the scene-level metrics.
The reported scores are arithmetic means over source scenes
with at least one eligible pair.

\paragraph{Metrics and aggregation.}
For source scene $u$, let $\mathcal P_u$ be its eligible GT pairs and
$\mathcal D_u\subseteq\mathcal P_u$ the pairs detected in both views.
For pair $p$ and view $v\in\{A,B\}$, let $\hat{\mathbf c}_{p,v}$ be the predicted world-coordinate
center and $e_{p,v}$ its distance to the corresponding GT center.
We compute
\[
\begin{aligned}
C_u &= 100\,\frac{|\mathcal D_u|}{|\mathcal P_u|},\\
J_u &= \frac{100}{|\mathcal P_u|}
       \sum_{p\in\mathcal D_u}
       \mathbf{1}\!\left[\max(e_{p,A},e_{p,B})\leq2\,\mathrm m\right].
\end{aligned}
\]
Here $C_u$ is Dual det., and $J_u$ is Joint@2m.
NuScenes uses 300 original labeled timestamps without GT interpolation.
Waymo and PAV use the 16 future times at $0.1$--$1.6$\,s in each window, excluding the conditioning frame.

\begin{table}[tp]
\centering
\caption{\textbf{Cross-view consistency from independent monocular 3D detection.}
Scores colored in red and orange indicate the best and second-best performance respectively.}
\label{tab:crossview_mono3d_all}
\begingroup
\footnotesize
\setlength{\tabcolsep}{3pt}
\renewcommand{\arraystretch}{1.06}
\begin{tabular}{lccc}
\toprule
Method & \shortstack{Native resolution}
& \shortstack{Dual det. (\%)$\uparrow$}
& \shortstack{Joint@2m (\%)$\uparrow$} \\
\midrule
\multicolumn{4}{l}{\textbf{(a) PAV}} \\
Cosmos3-Transfer~\cite{nvidia2026cosmos3} & $1280\times720$ & \cellcolor{second}$28.47$ & \cellcolor{second}$11.11$ \\
Cosmos3-Sim~\cite{nvidia2026cosmos3} & $1280\times720$ & $26.22$ & $9.89$ \\
\textbf{Ours (Bi.)} & $1280\times704$ & \cellcolor{best}$30.20$ & \cellcolor{best}$11.36$ \\
\textbf{Ours (AR)} & $832\times480$ & $26.54$ & $9.75$\\
\midrule
\multicolumn{4}{l}{\textbf{(b) nuScenes}} \\
CTSD-3.5~\cite{opendwm} & $448\times256$ & $31.94$ & $16.33$  \\
UniMLVG~\cite{chen2024unimlvg} & $448\times256$ & $52.49$ & \cellcolor{second}$26.45$ \\
MagicDrive-V2~\cite{MagicDriveV2} & $800\times424$ & \cellcolor{best}$54.81$ & $24.91$ \\
OmniNWM~\cite{li2026omninwmomniscientdrivingnavigation} & $800\times448$ & $42.85$ & $18.42$ \\
\textbf{Ours (Bi.)} & $1280\times704$ & \cellcolor{second}$54.58$ & \cellcolor{best}$27.33$ \\
\midrule
\multicolumn{4}{l}{\textbf{(c) Waymo}} \\
CTSD-3.5~\cite{opendwm} & $448\times256$ & $37.46$ & $5.57$\\
UniMLVG~\cite{chen2024unimlvg} & $448\times256$ & $56.64$ & \cellcolor{second}$13.04$ \\
DFoT~\cite{song2025historyguidedvideodiffusion} & $448\times256$ & \cellcolor{second}$62.49$ & $10.82$ \\
\textbf{Ours (Bi.)} & $1280\times704$ & \cellcolor{best}$63.75$ & \cellcolor{best}$16.98$ \\

\bottomrule
\end{tabular}
\endgroup
\end{table}

\paragraph{Results.}
Table~\ref{tab:crossview_mono3d_all} reports the metrics for the retained methods.
Ours (Bi.) obtains the highest generated-video Joint@2m on all three datasets:
27.33\% on nuScenes, 16.98\% on Waymo, and 11.36\% on PAV.
It also has the highest dual-detection coverage on Waymo and PAV, at 63.75\% and 30.20\%.
On PAV, the four-step Ours (AR) variant at $832\times480$ achieves 26.54\% coverage and 9.75\% Joint@2m, demonstrating performance comparable to the autoregressive model Cosmos3-Sim.

\subsection{Detailed Controllability Results}
\label{sec:detailed_perception}
\paragraph{Protocol and scope.}
Tables~\ref{tab:nuscenes_perception_detailed} and~\ref{tab:waymo_perception_detailed}
expand the main-table controllability results into per-class AP and three geometric error measures.
Class AP averages the four ground-plane center-distance thresholds $0.5/1/2/4$\,m;
mAP averages class AP. At the 2\,m matching threshold, mATE measures translation error,
mASE measures $1-\mathrm{IoU}$ after aligning predicted and GT centers/orientations,
and mAOE measures orientation error in radians, using the original recall-accumulation rules.

\paragraph{nuScenes.}
We retain the five-view BEVFormer~\cite{BEVFormer} evaluation on 150 scenes and 300 original labeled future timestamps, with ten classes and no interpolation of object labels.
Orientation error excludes traffic cones according to the original protocol.
Ours (Bi.) achieves the highest generated-video class AP in all ten categories.
UniMLVG has the lowest generated-video mATE and mASE, while Ours (Bi.) has the lowest mAOE, showing that detection and matched-box errors provide complementary information.

\begin{table*}[tp]
\centering
\caption{\textbf{Detailed perception results on nuScenes.}
Class AP and mAP are percentages averaged over $0.5/1/2/4$\,m thresholds.
The bottom rows report translation, scale and orientation errors at 2\,m.
Red and orange shading mark the best and second-best generated-video results per row, excluding the real reference.}
\label{tab:nuscenes_perception_detailed}
\begingroup\footnotesize
\setlength{\tabcolsep}{3pt}
\renewcommand{\arraystretch}{1.04}
\begin{tabular*}{\textwidth}{@{\extracolsep{\fill}}lcccccc@{}}
\toprule
Metric / class & CTSD-3.5~\cite{opendwm} & UniMLVG~\cite{chen2024unimlvg} & MagicDrive-V2~\cite{MagicDriveV2} & OmniNWM~\cite{li2026omninwmomniscientdrivingnavigation} & \textbf{Ours (Bi.)} & Real reference \\
\midrule
Car AP$\uparrow$ & $18.33$ & \cellcolor{orange!25}$25.06$ & $22.39$ & $17.14$ & \cellcolor{red!25}$27.75$ & $35.70$ \\
Truck AP$\uparrow$ & $7.92$ & \cellcolor{orange!25}$12.13$ & $7.37$ & $10.79$ & \cellcolor{red!25}$16.98$ & $24.61$ \\
Bus AP$\uparrow$ & $11.76$ & \cellcolor{orange!25}$14.97$ & $4.51$ & $10.73$ & \cellcolor{red!25}$15.85$ & $24.57$ \\
Trailer AP$\uparrow$ & $1.91$ & \cellcolor{orange!25}$4.83$ & $3.05$ & $3.69$ & \cellcolor{red!25}$6.77$ & $5.64$ \\
Construction vehicle AP$\uparrow$ & $0.27$ & \cellcolor{orange!25}$0.99$ & $0.00$ & $0.61$ & \cellcolor{red!25}$2.09$ & $4.29$ \\
Pedestrian AP$\uparrow$ & $7.37$ & \cellcolor{orange!25}$17.91$ & $15.20$ & $11.52$ & \cellcolor{red!25}$25.77$ & $38.94$ \\
Motorcycle AP$\uparrow$ & $0.38$ & $0.20$ & $0.41$ & \cellcolor{orange!25}$0.57$ & \cellcolor{red!25}$10.55$ & $32.48$ \\
Bicycle AP$\uparrow$ & $0.00$ & \cellcolor{orange!25}$0.57$ & $0.00$ & $0.01$ & \cellcolor{red!25}$3.83$ & $18.34$ \\
Traffic cone AP$\uparrow$ & $17.63$ & $18.00$ & $27.46$ & \cellcolor{orange!25}$29.73$ & \cellcolor{red!25}$39.42$ & $46.55$ \\
Barrier AP$\uparrow$ & $14.61$ & $18.76$ & $28.55$ & \cellcolor{orange!25}$28.68$ & \cellcolor{red!25}$32.34$ & $36.39$ \\
\midrule
mAP (\%)$\uparrow$ & $8.02$ & $11.34$ & $10.89$ & \cellcolor{orange!25}$11.35$ & \cellcolor{red!25}$18.13$ & $26.75$ \\
mATE (m)$\downarrow$ & $0.936$ & \cellcolor{red!25}$0.841$ & $0.930$ & $0.919$ & \cellcolor{orange!25}$0.853$ & $0.761$ \\
mASE$\downarrow$ & $0.343$ & \cellcolor{red!25}$0.307$ & $0.334$ & $0.317$ & \cellcolor{orange!25}$0.309$ & $0.287$ \\
mAOE (rad)$\downarrow$ & $0.868$ & \cellcolor{orange!25}$0.615$ & $0.899$ & $0.705$ & \cellcolor{red!25}$0.521$ & $0.449$ \\

\bottomrule
\end{tabular*}\endgroup
\end{table*}

\begin{table*}[tp]
\centering
\caption{\textbf{Detailed perception results on Waymo.}
Frozen CoIn3D evaluator on 199 scenes and 3,184 future five-camera observations.
Class AP and mAP are percentages averaged over $0.5/1/2/4$\,m center-distance thresholds.
The three GT class counts are 35,671 vehicles, 15,104 pedestrians and 266 cyclists.
Red and orange shading mark the best and second-best generated-video results per row, respectively, excluding the real reference.}
\label{tab:waymo_perception_detailed}
\begingroup\footnotesize
\setlength{\tabcolsep}{4pt}
\renewcommand{\arraystretch}{1.04}
\begin{tabular*}{\textwidth}{@{\extracolsep{\fill}}lccccc@{}}
\toprule
Metric / class & CTSD-3.5~\cite{opendwm} & UniMLVG~\cite{chen2024unimlvg} & DFoT~\cite{song2025historyguidedvideodiffusion} & \textbf{Ours (Bi.)} & Real reference \\
\midrule
Vehicle AP$\uparrow$ & $20.58$ & $23.92$ & \cellcolor{orange!25}$26.25$ & \cellcolor{red!25}$44.53$ & $49.57$ \\
Pedestrian AP$\uparrow$ & $14.83$ & $21.38$ & \cellcolor{orange!25}$22.23$ & \cellcolor{red!25}$32.76$ & $39.98$ \\
Cyclist AP$\uparrow$ & $4.31$ & $6.97$ & \cellcolor{orange!25}$8.27$ & \cellcolor{red!25}$13.93$ & $24.41$ \\
\midrule
mAP (\%)$\uparrow$ & $13.24$ & $17.42$ & \cellcolor{orange!25}$18.91$ & \cellcolor{red!25}$30.41$ & $37.99$ \\
mATE (m)$\downarrow$ & $1.131$ & $1.069$ & \cellcolor{orange!25}$1.021$ & \cellcolor{red!25}$0.773$ & $0.663$ \\
mASE$\downarrow$ & $0.248$ & \cellcolor{red!25}$0.237$ & \cellcolor{orange!25}$0.247$ & $0.251$ & $0.239$ \\
mAOE (rad)$\downarrow$ & $0.513$ & \cellcolor{orange!25}$0.512$ & $0.519$ & \cellcolor{red!25}$0.455$ & $0.428$ \\

\bottomrule
\end{tabular*}\endgroup
\end{table*}

\paragraph{Waymo.}
We use the frozen CoIn3D detector~\cite{CoIn3D} and the same 199-scene cohort as the main table, with 16 future times per scene (3,184 five-camera observations).
The three evaluated classes are vehicle, pedestrian and cyclist, with 35,671, 15,104 and 266 object-time GT annotations, respectively.
Ours (Bi.) has the highest generated-video AP in all three classes and the lowest mATE and mAOE.

\end{document}